\documentclass[preprint,12pt,a4paper,nopreprintline]{elsarticle}
\usepackage[utf8]{inputenc}
\usepackage[T1]{fontenc}
\usepackage[top=2.4cm,bottom=2.2cm,left=2.0cm,right=2.0cm]{geometry}
\usepackage[english]{babel}
\usepackage{lmodern,microtype}
\usepackage{amsmath,amssymb,amsthm,mathtools}
\usepackage{graphicx,booktabs,tabularx,longtable,array,multirow,adjustbox}
\usepackage{enumitem,needspace,seqsplit,float,placeins}
\usepackage{algorithm,algpseudocode}
\usepackage{xcolor}
\colorlet{revisionblue}{black}
\colorlet{revisionred}{black}
\usepackage[colorlinks=true,linkcolor=black,citecolor=black,urlcolor=black]{hyperref}
\usepackage{xurl}
\newenvironment{revision}{\par\begingroup\color{revisionblue}\hypersetup{allcolors=revisionblue}}{\par\endgroup}
\newcommand{\revisioncolor}{\color{revisionblue}\hypersetup{allcolors=revisionblue}}
\newcommand{\latestrevisioncolor}{\color{revisionred}\hypersetup{allcolors=revisionred}}
\newenvironment{latestrevision}{\par\begingroup\latestrevisioncolor}{\par\endgroup}
\biboptions{numbers,sort&compress}
\graphicspath{{figures/}}
\renewcommand{\arraystretch}{1.12}
\setlist{nosep,topsep=4pt}
\newcolumntype{Y}{>{\raggedright\arraybackslash}X}
\newtheorem{proposition}{Proposition}
\newtheorem{lemma}{Lemma}

\theoremstyle{definition}
\newtheorem{definition}{Definition}
\newtheorem{problem}{Problem}
\theoremstyle{plain}

\newcommand{\key}{\mathcal K}
\newcommand{\hashid}[1]{{\ttfamily\footnotesize\seqsplit{#1}}}
\providecommand{\doi}[1]{\href{https://doi.org/#1}{\nolinkurl{#1}}}

\newcommand{\RevisedRows}{34\,560}

\hypersetup{pdftitle={Dependency-Projected Fitness Reuse in Evolutionary Prompt Search for Large Language Models},pdfauthor={Hari Mohan Pandey}}
\journal{Information Sciences}
\makeatletter
\@namedef{dpfr@revisedbib@zhou2022ape}{}
\@namedef{dpfr@revisedbib@yang2023opro}{}
\@namedef{dpfr@revisedbib@yuksekgonul2024textgrad}{}
\@namedef{dpfr@latestbib@heydonPrecise}{}
\@namedef{dpfr@latestbib@acarSelective}{}
\@namedef{dpfr@latestbib@tiwariFst}{}
\@namedef{dpfr@latestbib@chenAdaGepa}{}
\@namedef{dpfr@latestbib@begumHierarchical}{}
\AtBeginDocument{%
  \hypersetup{allcolors=black}%
  \let\dpfr@bibitem\bibitem
  \RenewDocumentCommand{\bibitem}{om}{%
    \color{black}\hypersetup{allcolors=black}%
    \IfNoValueTF{#1}{\dpfr@bibitem{#2}}{\dpfr@bibitem[#1]{#2}}%
    \@ifundefined{dpfr@revisedbib@#2}{}{\revisioncolor}%
    \@ifundefined{dpfr@latestbib@#2}{}{\latestrevisioncolor}%
  }%
}
\makeatother
\makeatletter
\renewcommand\paragraph{\@startsection{paragraph}{4}{\z@}{8pt plus 2pt minus 1pt}{4pt}{\normalfont\normalsize\bfseries}}
\makeatother
\begin{document}
\begin{frontmatter}
\title{Dependency-Projected Fitness Reuse in Evolutionary Prompt Search for Large Language Models}

\author[inst1]{Hari Mohan Pandey\corref{cor1}}
\ead{hpandey@bournemouth.ac.uk}
\ead{profharimohanpandey@gmail.com}

\author[inst2]{David Windridge}
\ead{d.windridge@mdx.ac.uk}

\author[inst3]{Marcello Trovati}
\ead{mtrovati@lancashire.ac.uk}

\author[inst1]{Yan Gong}
\ead{ygong@bournemouth.ac.uk}

\author[inst4,inst5]{Eiman Kanjo}
\ead{eiman.kanjo@ntu.ac.uk}

\cortext[cor1]{Corresponding author}

\address[inst1]{Faculty of Science and Technology, Bournemouth University, United Kingdom}
\address[inst2]{Department of Computer Science, Middlesex University, United Kingdom}
\address[inst3]{School of Business, University of Lancashire, United Kingdom}
\address[inst4]{Department of Computer Science, Nottingham Trent University, United Kingdom}
\address[inst5]{Department of Computer Science, Imperial College London, United Kingdom}

\begin{abstract}
Reflective prompt search uses scores, outputs and diagnostics to decide which instructions to revise. Dependency-Projected Fitness Reuse (DPFR) applies selective memoization to complete evaluation records. Candidate revisions can share a record when their task dependencies are unchanged. With sound keys and deterministic execution, a hit preserves feedback, and conservative reservations bound fresh batch work. At equal logical budgets, DPFR-EA and full evaluation agreed on selected genomes and held-out scores at 1,152 workflow checkpoints. At 512 fresh executions per epoch, mean held-out success rose from 67.4\% to 76.8\%, with gains in distributed and global drift surviving Holm correction. All 19 coupled comparisons across four language models agreed on records and reflection streams. In replay of 665 archived GEPA requests, projected keys yielded 304 record hits compared with 108 for full-candidate keys. Exact-request caching matched DPFR's actor savings. Adding a separate scorer cache reduced scorer calls to 243, compared with 361 for DPFR. A whole-record key based on task and actor output returned stale reflection inputs on 35 of 339 hits. Repeatable gains in language-model task quality and end-to-end speed remain unproven.

\end{abstract}

\begin{keyword}
Dependency analysis \sep evolutionary computation \sep fitness evaluation \sep large language models \sep prompt optimization
\end{keyword}

\end{frontmatter}
\thispagestyle{plain}

\section{Introduction}

\subsection{Motivation and Research Problem}

\begin{revision}
Evolutionary prompt search repeatedly evaluates candidate instructions to guide variation and selection \cite{evoprompt,promptbreeder,gepa}. In reflective search, an evaluation also supplies the output and diagnostics that guide the next revision. For example, changing the arithmetic instruction in a program with separate task modules can leave its sentiment evaluation unchanged. Recomputing that evaluation spends part of the search budget on a record that may already be available. At the same time, two zero-scoring answers can reveal different failures and lead to different revisions. A reuse decision must therefore account for every field read by the optimizer.

\begin{latestrevision}
DPFR applies selective memoization to the complete task record used by reflective search. Its keys cover the candidate components read by a task and the resources that can affect its record. A restricted renderer checker identifies template dependencies, and the evaluator declares downstream resources. Batch admission reserves fresh work before execution. A fixed logical budget lets us check record and trajectory agreement on a common stream. A fixed fresh-execution budget lets the optimizer spend saved work on additional proposals.
\end{latestrevision}

\subsection{Research Questions and Contributions}

\begin{enumerate}[label=\textbf{RQ\arabic*:},leftmargin=3.4em]
\item When does reuse preserve the complete evaluation record and the coupled search trajectory?
\item {\latestrevisioncolor How much work does reuse avoid under logical and fresh-execution budgets, and how do the results depend on the cache key and the stage being cached?}
\item Do the physical language-model comparisons show repeatable gains in held-out quality?
\item How do missing dependencies, resource changes, and stochastic scores affect the validity of reuse?
\end{enumerate}

\begin{latestrevision}
We make explicit the conditions under which reuse preserves a reflective optimizer's observations and the fresh-work budget. The experiments distinguish the effect of the key from the effect of the cached object. Full-candidate and projected keys retrieve the same kind of record. Exact-request, post-render record, and separate scorer caches test how much work can be avoided at different stages. The replay also checks whether apparently interchangeable outputs can carry different reflection inputs. The workflow and model studies then address the effects on search under their respective budgets.
\end{latestrevision}
\end{revision}

\subsection{Organization}
Section~\ref{sec:related} reviews related work and identifies the research gap. Section~\ref{sec:theory} formulates the evaluation reuse problem, and Section~\ref{sec:validity} establishes the conditions for valid reuse and analyzes its cost. Section~\ref{sec:mechanism} presents the DPFR procedure. Section~\ref{sec:evaluation} reports and discusses the experiments, and Section~\ref{sec:conclusion} summarizes the findings.

\section{Related Work and Research Gap}\label{sec:related}

\begin{revision}
\subsection{Evolutionary and Reflective Prompt Optimization}

\begin{latestrevision}
EvoPrompt uses language models to implement evolutionary variation, and Promptbreeder evolves task and mutation prompts \cite{evoprompt,promptbreeder}. GEPA uses execution feedback to revise instructions and caches per-example outputs and scores under candidate and split identities \cite{gepa,gepaSoftware}. Tiwari et al.\ reuse GEPA responses and rewards for matching problem--prompt pairs during reinforcement learning \cite{tiwariFst}. AdaGEPA uses cached performance to select examples for the next reflection batch \cite{chenAdaGepa}. DPFR keeps the logical policy fixed in the coupled comparisons and asks which complete task records remain valid across candidate changes. The model comparisons keep GEPA's native cache active.
\end{latestrevision}

APE selects candidate instructions using task scores, and OPRO conditions proposals on earlier solutions and their values \cite{zhou2022ape,yang2023opro}. MIPRO jointly searches instructions and demonstrations for modules of a language-model program, while TextGrad uses textual feedback to update program variables \cite{opsahlong2024mipro,yuksekgonul2024textgrad}. CAPO uses racing to manage evaluation expense and prompt length, and SEPO tracks edit effects over typed prompt units \cite{capo,sepo}. These studies motivate the focus on the information available to the policy and the work charged to search. Our experiments use GEPA as the reflective optimizer and vary the evaluation service.

\subsection{Computation Reuse and Fitness Prediction}

\begin{latestrevision}
Memoization stores results of earlier calls \cite{michie}. Heydon et al.\ use fine-grained dependencies to cache expensive function calls \cite{heydonPrecise}, and Acar et al.\ formalize selective memoization with explicit control over equality and dependencies \cite{acarSelective}. Self-adjusting computation and build systems also use dependency information to decide what must be recomputed \cite{acar,buildSystems}. In evolutionary computation, genetic programming caches repeated expression evaluations, and gray-box optimizers exploit known objective structure to recompute affected contributions \cite{gpCaching,bouter,andreadis}. DPFR uses these established ideas to define the unit of reuse for reflective search. A valid key must identify the score, generated output and reflection inputs under the same execution and resource identities.
\end{latestrevision}

Fitness approximation and surrogate-assisted search estimate an unobserved value or preference \cite{jinSurvey,tongSurrogates}. Examples include semantic surrogate genetic programming \cite{kattanSurrogate} and an LLM meta-surrogate for offline many-task optimization \cite{zhangMetaSurrogate}. A DPFR hit retrieves an earlier record whose key justifies returning it for the current request. The diagnostic-repair control addresses a separate issue of search design. Landscape characteristics can favour a direct repair policy when reliable failure locations and a small set of possible edits are available \cite{malanLandscapes}.

\subsection{Noisy and Stateful Evaluation}

\begin{latestrevision}
Under noisy fitness, repeating a cached draw and obtaining an independent draw have different statistical effects \cite{noisyEC}. A scalar confirmation spends fresh work and checks only the score. Agent workflows can depend on ordered observations, retained reflections and effects on persistent state \cite{react,reflexion,toolsandbox}. Begum et al.\ use dependency-aware invalidation for tool and workflow caches following writes \cite{begumHierarchical}. Here the dependency obligation also covers the feedback returned to the search policy. The evaluator must justify the reset or reproduce any required state transition before the service can reuse the record.
\end{latestrevision}
\end{revision}

\subsection{Positioning of the Present Research}
\label{sec:positioning}

GEPA uses execution feedback to revise instructions \cite{gepa}. Matching scorer inputs allow reuse of deterministic feedback. The complete task record also carries reflection inputs, which can differ even when the generated answer is the same. DPFR applies selective memoization to the complete record available to the optimizer \cite{heydonPrecise,acarSelective}. A sound dependency key permits lookup before rendering under deterministic execution. Sections~\ref{sec:theory} and~\ref{sec:validity} give the conditions for preserving the coupled search trajectory and bounding fresh work at admission.

The full-candidate and projected keys in Table~\ref{tab:positioning} cache the same record type, so their replay comparison isolates the effect of projection (Section~\ref{sec:boundaryreplay}). Coupled model runs check record and reflection agreement at a fixed logical budget. Workflow runs test whether reinvesting saved work improves held-out success under a common fresh-execution cap.

\begin{table}[!htbp]
\centering\footnotesize
\caption{Positioning of DPFR relative to prior work and the cache controls used in this study.}
\label{tab:positioning}
\setlength{\tabcolsep}{4pt}
\begin{tabularx}{\linewidth}{@{}>{\raggedright\arraybackslash}p{.25\linewidth}YY@{}}
\toprule
Approach & Information reused or estimated & Role in search or evaluation \\
\midrule
Reflective prompt search (GEPA) \cite{gepa,gepaSoftware}
& Per-example output and score keyed by candidate, split and example.
& Uses feedback to guide revisions. Its native cache stays active in the model runs. \\
\addlinespace[1pt]
Selective memoization and gray-box evaluation \cite{heydonPrecise,acarSelective,bouter,andreadis}
& Function results or objective contributions with tracked dependencies.
& Reuses valid results and recomputes affected contributions. \\
\addlinespace[1pt]
Fitness surrogates \cite{tongSurrogates,zhangMetaSurrogate}
& Predicted fitness or preference.
& Guides search using estimated evaluations. \\
\addlinespace[1pt]
Tool and workflow caching \cite{begumHierarchical}
& Tool or workflow results linked to resources.
& Invalidates dependent entries after resource writes. \\
\addlinespace[1pt]
Exact-request and scorer caches
& Model output and scorer feedback keyed separately.
& Reuses stage results and assembles the record with current reflection inputs. \\
\addlinespace[1pt]
Full-candidate and post-render record caches
& Complete record keyed by task and the full candidate or rendered request.
& Restores the full record on a match. The request key requires rendering. \\
\midrule
\textbf{DPFR (this study)}
& Complete record keyed by task, execution identity and projected dependencies.
& Can restore records before rendering across revisions. Reserves fresh work at admission. \\
\bottomrule
\end{tabularx}
\end{table}

\FloatBarrier

\section{Problem Formulation}\label{sec:theory}
\begin{revision}
\subsection{Problem Statement}

\begin{problem}[Record-preserving evaluation reuse]\label{prob:reuse}
Fix a deterministic evaluator $\mathcal E$, a search policy $\Pi$, and a sound dependency boundary. Let $\Gamma_0$ be a valid initial cache with at most $J$ records, and let $B_0=B$ be the initial fresh-execution budget. The admissible family $\mathfrak A$ consists of causal services that use the submitted batch, current service state, and previously obtained records. For $A\in\mathfrak A$, let $M$ denote the length of its completed logical prefix, $\mathcal E_t=\mathcal E(q_t)$ the reference record for request $q_t$, and $\widetilde{\mathcal E}_t^A$ the returned record. We seek an evidence-exact service satisfying
\begin{equation}
\begin{aligned}
\widetilde{\mathcal E}_t^A &= \mathcal E_t,
    && 0\le t<M,\\
\operatorname{size}(\Gamma_t^A) &\le J,
    && 0\le t\le M,\\
0\le a^A(Q_j) &\le r_j^A\le B_j^A,
    && \text{for every admitted batch }Q_j,\\
B_{j+1}^A &= B_j^A-a^A(Q_j),
    && \text{for every admitted batch }Q_j.
\end{aligned}
\label{eq:serviceproblem}
\end{equation}
Here $\operatorname{size}$ counts stored records, $r_j^A$ is the reservation, $a^A(Q_j)$ the actual charge, and $B_j^A$ the remaining budget at admission. A reservation larger than the remaining budget causes rejection before execution or live cache mutation. The service must also preserve the declared reset or post-state contract.
\end{problem}

The base service restores a valid resident record on a hit and invokes the evaluator on a miss. A completed hit incurs charge zero and a completed fresh evaluation incurs charge one. If $H^A(M)$ counts hits in the completed prefix, then
\[
N_{\mathrm{fresh}}^A(M)=M-H^A(M)\le N_{\mathrm{fresh}}^{\mathrm{full}}(M)=M.
\]
This comparison uses the same $M$ requests. A positive hit count gives a strict saving in completed base executions. Started aborts are charged in the batch ledger even when they contribute no completed logical case. The service objective concerns preservation and avoided fresh work on the served prefix. Held-out quality is assessed separately.
\end{revision}

\subsection{Notation and Abbreviations}\label{sec:notation}

Table~\ref{tab:nomenclature} lists the notation used in this section and the subsequent validity and cost analysis.
\begin{table}[!htbp]
\centering\footnotesize
\caption{Principal symbols used in the problem formulation and validity analysis.}
\label{tab:nomenclature}
\setlength{\tabcolsep}{4pt}
\renewcommand{\arraystretch}{0.90}
\begin{adjustbox}{max width=\linewidth,max totalheight=0.86\textheight}
\begin{tabular}{@{}p{.25\linewidth}p{.67\linewidth}@{}}
\toprule
Symbol & Meaning\\
\midrule
$\mathcal C,\mathcal G_c,g,\mathcal G$ & Candidate components, admissible values, candidate assignment and candidate space.\\
$x,X,w,w_x$ & Task identity, development task set, represented starting state and fixed reset state for task $x$.\\
$\epsilon$ & Pinned execution identity: renderer, model, decoding, evaluator, scorer, evidence schema and resource-identity policy.\\
$\mathcal E=(y,z),\mathcal R$ & Complete evaluation record, its score and optimizer-visible evidence, and the complete-record space.\\
$\mathcal V_x,\mathcal W$ & Admissible input domain and represented state space.\\
$P_x,D_x,D_x^g,D_x^w,\key_x,\operatorname{hash}$ & Dependency projection, candidate and state read sets, task key and fingerprint function.\\
$s_t,\Pi,\mathcal Q_\Pi,\mathcal U_\Pi,\omega_t^Q,\omega_t^T$ & Policy state, fixed search policy, request rule, state transition and coupled random choices.\\
$q_t,\mathcal E_t,\widetilde{\mathcal E}_t$ & Request, reference fresh record and service-returned record at logical index $t$.\\
$\Gamma_t,A,\mathfrak A,a_t$ & Cache-service state, service, admissible causal service family and fresh-execution charge.\\
$Q_j,I_j,q_i,u_i,r_j,a(Q_j),B_j$ & Ordered batch and its index set, request, work bound, reservation, actual batch charge and remaining budget.\\
$N_{\rm log},N_{\rm fresh},M,H,h$ & Served logical cases, fresh executions charged to them, served-case count, hit count and hit fraction.\\
$B,J,L$ & Initial fresh-execution budget, cache capacity in records and proposal cap.\\
$\widehat F_X$ & Mean development score over the fixed task set $X$.\\
$K_x,F_K$ & Key map and the record-valued factor through which it may factor.\\
$c_k,c_h,c_e,c_s,C_i$ & Key/lookup, restoration, execution, storage and invalidation costs.\\
$T_{\rm cache},T_{\rm full}$ & Cached and full-evaluation cost accounts.\\
DPFR & Dependency-projected fitness reuse.\\
\bottomrule
\end{tabular}
\end{adjustbox}
\end{table}

\subsection{The Evaluation Interface}

Let $\mathcal C$ be a finite set of instruction components, and let $\mathcal G_c$ be the admissible values of component $c$. A candidate $g\in\mathcal G=\prod_{c\in\mathcal C}\mathcal G_c$ assigns one value to each component; $\mathcal G$ is nonempty. The task identity $x$ binds the public input, reference and scorer-relevant metadata. Let $\mathcal W$ be the space of represented states; $w$ contains the starting world state, tool identities and contracts. The shared execution identity $\epsilon$ fixes the renderer, model weights or immutable model identifier, decoding settings, evaluator, scorer, evidence schema and resource-identity policy. For fixed $x$ and $\epsilon$, let $\mathcal V_x\subseteq\mathcal G\times\mathcal W$ be the admissible pairs $(g,w)$ on which evaluation returns a deterministic complete record; exactness is claimed only on this domain.

An evaluation is the mapping
\begin{equation}
 \mathcal E(g,x,w,\epsilon)=(y,z),
 \label{eq:evaluation}
\end{equation}
where $y\in[0,1]$ is the normalized task score and $z$ contains every non-score field that the optimizer can inspect. More precisely, $z$ comprises the generated text, prediction, diagnostics and other evidence fields that the request rule or policy transition may read, directly or through the policy state. It excludes service diagnostics that the policy cannot inspect. The score and evidence together form the complete record in $\mathcal R$. The experiments use bounded success scores. Equation~\eqref{eq:evaluation} defines the record boundary: equal scores alone do not imply equal evaluations.

\begin{revision}
A dependency projection $P_x$ maps an admissible pair $(g,w)$ to its retained candidate and state coordinates. It is sound on $\mathcal V_x$ when the following implication holds for every pair of admissible inputs, with $x$ and $\epsilon$ fixed:
For all $(g,w),(g',w')\in\mathcal V_x$,
\begin{equation}
 P_x(g,w)=P_x(g',w')\ \Longrightarrow\
 \mathcal E(g,x,w,\epsilon)=\mathcal E(g',x,w',\epsilon).
 \label{eq:sound}
\end{equation}
This is noninterference for the complete record. The projection must include score and evidence dependencies, including branch conditions and diagnostic fields; a single execution trace is insufficient if an omitted field can change a branch or later read. Section~\ref{sec:keycriterion} gives the additional assumptions.
\end{revision}

\begin{revision}
For a component-wise dependency set $D_x$, write $D_x^g$ and $D_x^w$ for its tagged candidate and state coordinates. We define $P_x(g,w)=(g|_{D_x^g},w|_{D_x^w})$; thus the projection is exactly the pair of retained coordinates. The corresponding key is
\begin{equation}
 \key_x(g,w)=\operatorname{hash}\bigl(x,\epsilon,P_x(g,w)\bigr).
 \label{eq:key}
\end{equation}
Equation~\eqref{eq:key} binds task and execution identities to the projection. The full state is the fallback when a smaller projection is unjustified. Fingerprints identify interface and semantics; scorer or schema changes alter $\epsilon$. Hashing must be unambiguous and injective on relevant inputs, or collisions negligible (Section~\ref{sec:keycriterion}).
\end{revision}

A valid initial cache $\Gamma_0$ contains only entries $(\key_x(g,w),\mathcal E(g,x,w,\epsilon))$ produced by charged fresh executions under the corresponding task, execution identity, sound projection, schema and state contract (Definition~\ref{def:sound}). Matching scores or similar candidates do not establish validity.

\subsection{Search Objective and Policy State}
For a nonempty development set $X$ with fixed reset states $w_x$ and execution identity $\epsilon$, the search score is
\begin{equation}
 \widehat F_X(g)=\frac{1}{|X|}\sum_{x\in X}y(g,x,w_x,\epsilon).
 \label{eq:objective}
\end{equation}
Equation~\eqref{eq:objective} describes the scalar criterion used by prompt search. It is not the reuse-service objective: DPFR neither optimizes search quality nor predicts unseen fitness. Held-out performance is separate and its references do not enter physical-study proposal feedback.

Let $\Pi$ be the fixed proposal, selection, reflection and logical stopping policy. A request is one tuple $q_t=(g_t,x_t,w_t,\epsilon_t)$ for a task evaluation. A logical case is a request admitted and completed by the service. An execution physically invokes the evaluator; an evaluation is the mapping in \eqref{eq:evaluation}; a hit returns a valid stored record without a fresh execution. A batch $Q_j$ is an ordered sequence of requests submitted for one admission decision. Index $t$ counts served logical cases and $i$ indexes requests within a batch.

Let $\widetilde{\mathcal E}_t$ denote the record returned by the service; let $\Gamma_t$ denote its cache-service state. At logical index $t$, the policy rule and transition are
\begin{equation}
 \begin{aligned}
 q_t&=\mathcal Q_\Pi(s_t;\omega_t^Q)
       =(g_t,x_t,w_t,\epsilon_t),\\
 \mathcal E_t&=\mathcal E(g_t,x_t,w_t,\epsilon_t),\\
 s_{t+1}&=\mathcal U_\Pi(s_t,q_t,\widetilde{\mathcal E}_t;\omega_t^T).
 \end{aligned}
 \label{eq:policy}
\end{equation}
Equation~\eqref{eq:policy} indexes transitions per logical case. The state $s_t$ contains the population, archive, reflection history and represented world state affecting later requests. The policy sees only $\widetilde{\mathcal E}_t$, never $a_t$, $\Gamma_t$ or service diagnostics. The random choices are coupled across services independently of cache service; cache coverage and elapsed time do not steer this comparison. Evidence-exactness gives $\widetilde{\mathcal E}_t=\mathcal E_t$.

\begin{revision}
Proposition~\ref{prop:logical} applies to the per-case transitions in \eqref{eq:policy}. Figure~\ref{fig:architecture} also allows a policy to update once per batch. In that setting, couple the runs at batch boundaries. Equal policy states and coupled proposal randomness yield the same ordered requests. Evidence-exact returns give the batch transition the same ordered records and represented state in both runs. The same transition and random choices therefore give the same next policy state, so induction applies through the common admitted batches. Within-batch agreement of policy states is relevant only when the policy defines such states.
\end{revision}

\subsection{Record-Preserving Evaluation Reuse}
Let $\Gamma_t$ contain cache membership, complete stored records, retention order, resource memberships and eviction randomness. In the deterministic base service, each completed admitted request either executes the evaluator once or restores an earlier record. A stored record must originate from a charged fresh execution under the same justified identity; an unseen record cannot be supplied by prediction. The base service attempts each request at most once, so its per-request charge satisfies $a_t\in\{0,1\}$. Retries or confirmation draws are different procedures and require larger finite work bounds $u_i$ in batch admission; an unbounded retry policy has no finite reservation guarantee.

Every started execution is charged, including one that aborts before producing a record. An abort produces no cache entry or optimizer-visible return. It is not a hit or completed logical case, so the service fails Definition~\ref{def:exactservice} for that request; its charge still consumes the batch budget. A preflight-rejected batch starts no execution, returns no record, does not advance the logical index and leaves live cache state, evaluation counters and eviction randomness unchanged.

\begin{definition}[Evidence-exact service]\label{def:exactservice}
A service $A$ is evidence-exact on a declared domain if, for every admitted request $q_t$, it returns a record $\widetilde{\mathcal E}_t=\mathcal E_t$ and preserves the declared reset or post-state contract. Its service transition is
\begin{equation}
 A(\Gamma_t,q_t)=(\widetilde{\mathcal E}_t,\Gamma_{t+1},a_t),
 \qquad a_t\in\{0,1\},
 \label{eq:service}
\end{equation}
where $a_t=1$ charges one fresh base execution and $a_t=0$ denotes a valid hit. Admission and service use the same immutable request and execution identities. An abort with no record is a failed attempt outside the evidence-exact trace, not an exception that can be counted as an exact return.
\end{definition}
Equation~\eqref{eq:service} records the return and charge separately; the optimizer observes only the return.

\begin{definition}[Sound dependency projection]\label{def:sound}
For fixed task identity $x$ and execution identity $\epsilon$, $P_x$ is sound on $\mathcal V_x$ if and only if, for all $(g,w),(g',w')\in\mathcal V_x$, $P_x(g,w)=P_x(g',w')$ implies $\mathcal E(g,x,w,\epsilon)=\mathcal E(g',x,w',\epsilon)$.
\end{definition}

\begin{revision}
Algorithm~\ref{alg:admit} implements the admission constraints in \eqref{eq:serviceproblem}. Exact reservation follows justified shadow transitions. Otherwise, for an ordered batch $Q_j=(q_i)_{i\in I_j}$, the service reserves $\sum_{i\in I_j}u_i$, where $u_i$ bounds all charged work for $q_i$. A conservative bound can leave budget unused. Capacity measures stored records, and the cost of serving them is analysed in Section~\ref{sec:validity}.
\end{revision}

\begin{revision}
For a served prefix of $n$ logical cases, the two counters are
\begin{equation}
 N_{\rm log}(n)=n,\qquad
 N_{\rm fresh}(n)=\sum_{t=0}^{n-1}a_t.
 \label{eq:twoclocks}
\end{equation}
Equation~\eqref{eq:twoclocks} counts completed cases and their base executions; aborts are excluded from this served-prefix count but remain charged in the batch ledger. The fresh budget covers all started work, while logical limit and proposal cap $L$ stop search independently. Equal logical limits preserve policy states under Proposition~\ref{prop:logical}; equal fresh budgets can produce traces of different lengths. This is a budget effect, not a search-quality objective.
\end{revision}

\subsection{Stateful Evaluation Boundary}
If later requests observe the state left by the current request, the evaluation interface is augmented to return the relevant post-state:
\begin{equation}
 \mathcal E^{\rm state}(g,x,w,\epsilon)=(y,z,w^+),
 \label{eq:stateful}
\end{equation}
where $w^+$ is the represented state after the evaluation. In this stateful interface, $\widetilde{\mathcal E}_t$ is the augmented record and the policy transition in \eqref{eq:policy} receives $w^+$ as one of its fields. Equality of $(y,z)$ alone is insufficient when later requests can observe a different post-state. A hit must reproduce the required transition. The guarantees cover resettable boundaries or justified transition reproduction, not arbitrary side effects or persistent agent state.

\section{Validity and Cost Analysis}\label{sec:validity}\label{sec:budget}

\begin{revision}
This section states the conditions under which reuse preserves the evaluation record and the search trajectory, and separates those guarantees from execution-cost claims. First, Lemma~\ref{lem:keyfactor} characterizes when a key determines a complete record, and Proposition~\ref{prop:evidence} gives the hit-level preservation result. Proposition~\ref{prop:logical} then establishes trajectory preservation at the logical-case level, while Proposition~\ref{prop:budget} relates that result to a fresh-execution budget. The practical admission guarantee is established separately by Proposition~\ref{prop:admission} in Section~\ref{sec:admission}. Finally, the cost model identifies when avoided execution can offset the service overhead; it does not establish end-to-end acceleration.
\end{revision}

\subsection{Assumptions}

\begin{revision}
\begin{enumerate}[label=\textbf{Condition \arabic*.},leftmargin=*]
\item The projection includes all dependencies of the score and evidence, including branch conditions and diagnostic fields.
\item Model execution is deterministic for its pinned identity and settings. A seed and temperature zero identify settings. Determinism is a separate assumption.
\item Tools are deterministic given their arguments and represented starting state. The state boundary accounts for relevant external resources, time, and side effects.
\item Validation and scoring are deterministic on the declared domain. Section~\ref{sec:stochastic} studies stochastic scoring separately.
\item Cached records are complete, restored without mutation, and interpreted under the same schema.
\item Optimizer random streams, tie breaking, and policy transitions are coupled independently of the cache service.
\item Serialisation is unambiguous, and equal keys identify equal projected inputs. With cryptographic fingerprints the exact argument is conditional on no collisions.
\end{enumerate}
\end{revision}

Conditions~1--5 establish the record and state contract. Condition~6 is additionally required for trajectory coupling, and Condition~7 supplies the collision-free representation used by the projection-based hit proof. The conditions concern a declared evaluation domain; they do not give a distribution-free exactness guarantee for a remotely served stochastic model. In particular, a deterministic key does not make a stochastic score deterministic.

\begin{table}[!htbp]
\centering\small\revisioncolor
\caption{Validity conditions and corresponding failure controls. The checks cover the reported execution domains.}
\label{tab:conditionfailure}
\begin{tabularx}{\linewidth}{@{}p{.11\linewidth}Y Y@{}}
\toprule
Condition & Failure mode & Evidence in the evaluation\\
\midrule
1, 5 & A key merges different outputs or diagnostics, or a record is incomplete. & Truncated keys and an alternative diagnostic mask expose incorrect hits (Table~\ref{tab:certificate}, Section~\ref{sec:stochastic}).\\
2, 4 & The same nominal inputs yield a different generation or score. & Table~\ref{tab:modelaudit} audits repeated requests. Table~\ref{tab:stochastic} measures errors under score noise.\\
3 & A resource change makes an old record invalid. & Table~\ref{tab:invalidation} compares full flushing, indexed invalidation, versioned keys and a stale-key control.\\
6 & Different transitions or random draws lead to different requests. & Tables~\ref{tab:path} and~\ref{tab:exactness} compare paths at workflow checkpoints.\\
7 & Ambiguous serialisation or a collision merges distinct inputs. & The formal results assume unambiguous serialisation and collision-free keys on the domain.\\
\bottomrule
\end{tabularx}
\end{table}

\begin{revision}
Lemma~\ref{lem:keyfactor} uses a deterministic complete-record map. Proposition~\ref{prop:evidence} uses Conditions~1--5 and~7 to justify a hit. Proposition~\ref{prop:logical} additionally requires Condition~6, and Proposition~\ref{prop:budget} inherits those assumptions and the admission premises of Proposition~\ref{prop:admission}. Proposition~\ref{prop:request} counts generations on a fixed stream under its single-request and retention assumptions.
\end{revision}

\subsection{When a Key Determines the Complete Record}
\label{sec:keycriterion}

Fix a task identity $x$, an execution identity $\epsilon$ and an admissible input domain $\mathcal V$ of pairs $v=(g,w)$ on which evaluation returns a deterministic complete record. Write $\mathcal E_x(v)$ for that record and $K_x(v)$ for its key. Two inputs are record-equivalent when they produce the same $\mathcal E_x$. A valid key may merge inputs only within such an equivalence class. This makes the sufficient information requirement precise without demanding that the key distinguish every candidate.

\begin{lemma}[Exact key factorization]\label{lem:keyfactor}
Let $\mathcal R$ denote the complete-record space. Then
\begin{equation}
 \begin{gathered}
 [\,\exists F_K:K_x(\mathcal V)\to\mathcal R
 \text{ such that }\mathcal E_x=F_K\circ K_x\,]\\
 \Longleftrightarrow\quad
 [\,\forall v,v'\in\mathcal V,\quad
 K_x(v)=K_x(v')\ \Longrightarrow\ \mathcal E_x(v)=\mathcal E_x(v')\,].
 \end{gathered}
 \label{eq:keyfactor}
\end{equation}
When it exists, $F_K$ is unique on the attained keys $K_x(\mathcal V)$.
\end{lemma}
\begin{proof}
If $F_K$ exists, equal keys have equal images under $F_K$, so their complete records agree. Conversely, for each attained key $\kappa$, define $F_K(\kappa)=\mathcal E_x(v)$ for any $v$ with $K_x(v)=\kappa$. The implication makes this definition independent of the chosen input. Every attained key has such an input, so the function exists and its value is uniquely determined there.
\end{proof}

Thus each set of equal keys must lie inside one set of equal complete records. Equal scores alone are insufficient when evidence differs. The record-equivalence relation defines the coarsest valid partition: a key may merge any inputs in the same record-equivalence class, but it may not merge inputs with different records. This is a characterization, not a practical construction, because identifying the classes by executing every input would remove the intended saving. For the stateful interface in \eqref{eq:stateful}, the same criterion applies to the augmented record including its required post-state. Our checker supplies a conservative rendering projection; downstream record dependencies remain separate obligations. Lemma~\ref{lem:keyfactor} is a standard factorization argument used here to state that boundary, not a new general memoization result.

\begin{revision}
A conservative projection can split record-equivalent inputs and therefore reduce the attainable hit rate. In Table~\ref{tab:main}, DPFR-EA reduces fresh executions by 44.6\%, whereas the Oracle-dependency control reduces them by 73.2\%; the latter uses the executed plan as its known dependency set and is not the restricted checker used by DPFR-EA.
\end{revision}

\begin{proposition}[Evidence preservation]\label{prop:evidence}
If a sound projection is used, execution is deterministic on the stated domain, evidence is complete, and equal keys imply equal projected inputs, a hit equals a fresh evaluation record for the requesting candidate.
\end{proposition}
\begin{proof}
Equal keys identify equal task and execution identities and equal projections. Soundness gives equal full records by (\ref{eq:sound}), satisfying the criterion in Lemma~\ref{lem:keyfactor}. The stored record is the result of a prior fresh execution under that identity. Copying it therefore returns the record required for the current request.
\end{proof}

\begin{revision}
The proof uses Condition~7 to infer equality of projected inputs, then Condition~1 to infer equality of records; Conditions~2--5 establish deterministic execution and an intact complete record. This is stronger than the necessary condition in Lemma~\ref{lem:keyfactor}: record-equivalent inputs may have different projections and still share a valid key. Proposition~\ref{prop:evidence} uses the sufficient, projection-based direction only. The provenance of a resident record also depends on the valid-cache requirement in Problem~\ref{prob:reuse}, not on the seven conditions alone. The proposition packages a standard memoization argument. Its practical content lies in establishing soundness and enforcing the execution boundary, which we address in Section~\ref{sec:certificate}.
\end{revision}

\subsection{Coupled Search and Budget Equivalence}
\label{sec:coupling}

A logical case is one requested task evaluation admitted and completed by the service. A fresh execution physically runs the evaluator for a miss; a hit returns a resident complete record without that execution. A request is the immutable task-evaluation input, including its task and execution identities. A batch is the ordered group of requests submitted for one admission decision. A minibatch is the subset of task examples supplied together to one optimizer evaluation or reflection operation; it is not itself a cache-admission unit unless submitted as a batch. These meanings follow the Problem Formulation convention.

\begin{proposition}[Logical path preservation]\label{prop:logical}
Under Conditions~1--7 and the declared reset or justified post-state boundary, suppose the same initial optimizer and represented world state, proposal streams, task sequence and logical stopping rule are used, and no fresh-execution cap binds. Then an evidence-exact cache and full evaluation have identical policy states $s_t$ in \eqref{eq:policy} after every logical case.
\end{proposition}

\begin{proof}
Induct on the logical-case count. Equal current states and coupled randomness produce the same next request. Proposition~\ref{prop:evidence} supplies the same complete response. The declared reset or reproduced state transition also preserves the represented state for the next request. The common optimizer transition and tie-breaking rules then produce the same next state. A stopping rule based on the common logical history fires at the same point.
\end{proof}

\begin{revision}
Full evaluation means invoking the evaluator afresh for every logical case on the same request stream, without returning a stored task record. The proposition is indexed per logical case, not per batch; batches are admission units. It requires no binding fresh cap so that both services process the same logical sequence. Table~\ref{tab:exactness} checks the fixed-logical-budget implementation: DPFR-EA and the same-policy cache controls reproduce all 1,152 selected-genome observations and held-out scores of FullEA. Table~\ref{tab:path} checks the coupled comparison with unbounded FullEA at epoch boundaries. These are finite, same-machine checks and do not prove equality for every internal transition or another execution backend.
\end{revision}

Wall-clock stopping, mutation biased by cache coverage, or a cache-dependent population policy violates the shared-transition premise. Such changes may be useful algorithms, but their effects are separate from exact reuse.

\begin{proposition}[Nonbinding fresh-budget equivalence]\label{prop:budget}
Consider the common logical trajectory up to a proposal cap $L$. If the cached execution admits every evaluation batch on that trajectory within its fresh budget $B$, it follows full evaluation with a nonbinding fresh budget to the same cap. Here, ``follows'' means that the two services have identical policy states at every logical step through $L$. If the admission rule rejects a batch, whether using an exact shadow reservation or a conservative work bound, the budgeted cached run stops before serving that batch.
\end{proposition}

\begin{revision}
\begin{proof}
Until admission rejects a batch, Proposition~\ref{prop:logical} applies. If admission never rejects a batch, both runs reach $L$. If the rule rejects a batch, full evaluation can continue while the budgeted run stops. No earlier difference can be attributed to budget stopping. The admission safety used here is established by Proposition~\ref{prop:admission} in Section~\ref{sec:admission}.
\end{proof}
\end{revision}

\begin{revision}
This implication is one-directional: it states when a budgeted cached run follows an unbounded full-evaluation run, not the converse. Table~\ref{tab:path} reports 261 of 384 runs agreeing at every recorded epoch boundary; all 246 runs reaching the proposal cap in every epoch agree. Of the remaining 138 runs that do not reach the cap in every epoch, 15 still agree. These counts are derived from Table~\ref{tab:path}; they show that budget limitation does not necessarily produce an observed divergence. The finite comparison records selected genomes, minibatch scores and test scores at epoch boundaries, not every internal transition. The workflow experiments apply the fresh budget separately in each epoch, whereas Problem~\ref{prob:reuse} states a single initial budget $B$ over the served trace; the experiment is therefore an implementation check under its per-epoch accounting convention, not a direct test of every single-budget trace. More proposals can overfit a small minibatch; Proposition~\ref{prop:budget} does not imply better held-out fitness.
\end{revision}

\begin{revision}
Batch admission must account for ordered eviction and the cacheability of fresh results before changing live service state. Algorithm~\ref{alg:admit} provides exact shadow counts when its transitions are justified and conservative reservations otherwise. Conservative rejection can leave budget unused; it preserves safety without claiming optimal admission. Proposition~\ref{prop:admission} in Section~\ref{sec:admission} proves that an admitted batch cannot exceed its remaining fresh budget, provided the cache state is exclusive during reservation and service and the exact shadow transitions or conservative work bounds are valid.
\end{revision}

\subsection{Execution Cost and the Break-Even Condition}

For the deterministic base service, let $M>0$ be the number of served logical cases, $H\in\{0,\ldots,M\}$ the hit count, and $h=H/M$. Each miss executes once and each hit executes zero times, so the remaining fresh fraction is $1-h$. Equations~\eqref{eq:cost}--\eqref{eq:breakeven} compare two services on the same logical stream of $M$ cases, with every case supported by a key and with the cost constants held fixed within the phase being compared. The terms $c_k,c_h,c_e,c_s$ are per-case costs in a common unit, such as seconds or an equivalent accounting unit; $C_i$ is the total invalidation cost in that same unit. Here, $c_k$ is key construction and lookup, $c_h$ is record restoration, $c_e$ is fresh execution and scoring, and $c_s$ is storage plus per-miss retention and eviction work. $C_i$ accounts separately for resource-triggered invalidation.

With nonnegative key/lookup cost $c_k$, restoration cost $c_h$, execution cost $c_e$, storage cost $c_s$, and total invalidation cost $C_i$, a phase-specific constant-cost model is
\begin{equation}
 T_{\rm cache}=Mc_k+Hc_h+(M-H)(c_e+c_s)+C_i.
 \label{eq:cost}
\end{equation}

Compared with $T_{\rm full}=Mc_e$, positive savings require $Hc_e>Mc_k+Hc_h+(M-H)c_s+C_i$. These costs need not be constant across tasks; the equation states the accounting boundary, not a latency prediction. Reflection, setup, and final tests are additional accounts. Inexpensive synthetic tasks need not produce a wall-time gain. Concurrent CPU timings are descriptive.

For the constant-cost case, if $c_e+c_s>c_h$, the same condition gives an explicit break-even hit fraction:
\begin{equation}
 h>\frac{c_k+c_s+C_i/M}{c_e+c_s-c_h}.
 \label{eq:breakeven}
\end{equation}

A threshold at least one rules out a strict saving within this model. If the denominator is nonpositive, nonnegative service costs also rule it out. Thus a large hit count alone is insufficient: it matters how expensive the avoided work is, how much evidence must be copied, and how often identities change. Against an exact-request cache, $c_e$ must denote the remaining scoring and evidence work, with common request-cache costs accounted for on both sides; inserting the full model-generation cost would exaggerate the incremental benefit of task reuse.

\begin{revision}
Equation~\eqref{eq:cost} does not include the computation for shadow admission, work on unkeyed cases that bypass reuse, memory capacity or byte-level memory overhead, reflection, setup, validation selection, or held-out tests. The storage/retention term includes per-miss eviction work; $C_i$ is reserved for resource invalidation rather than ordinary capacity eviction. If eviction is not measured as part of $c_s$, its cost remains omitted. The measured service microbenchmark and the common-task CPU comparison are reported in Sections~\ref{sec:overhead} and~\ref{sec:repair}. Both provide descriptive cost measurements. Table~\ref{tab:overhead} compares different logical streams: DPFR-EA processes 48,601.9 logical cases and 5,994 proposals on average, whereas FullEA processes 3,072 logical cases and 321.6 proposals. Its CPU times of 0.280 and 0.014 seconds therefore fall outside the same-stream comparison in \eqref{eq:cost}.
\end{revision}

\subsection{Boundary Relative to Exact-Request Caching}

\begin{proposition}[Single-request inference boundary]\label{prop:request}
On a common logical stream, suppose each task record is a deterministic function of one model request and a deterministic scorer. Suppose a task-cache hit implies equality of the complete model request, both caches begin empty, exact-request caching retains all previous requests, and all inference is exposed to that cache. Then task-level reuse cannot save more actor generations than exact-request memoization.
\end{proposition}

\begin{revision}
\begin{proof}
The task-arm actor generations equal the number of task-cache misses. The request-arm actor generations equal the number of distinct model requests on the common stream. Every first occurrence of a model request is a task miss: if it were a task hit, the same request would already have occurred. Thus the number of task misses is at least the number of distinct requests, and task-level reuse cannot save more actor generations. For certified templates, the premise that a task hit implies request equality follows from Lemma~\ref{lem:render}: equal certified render dependencies produce the same rendered request under the pinned template configuration. Task-level reuse may additionally skip deterministic scoring and record assembly; those are separate costs.
\end{proof}
\end{revision}

\begin{revision}
\begin{latestrevision}
The inference bound compares a common logical stream with native GEPA caching active in both arms. Table~\ref{tab:modelcells} reports equal actor-generation counts for the physical task and request arms where both were run. To separate where a hit occurs from what it returns, consider a single-request task with actor request $m(q)$, output $o(q)$, current reflection inputs $I(q)$, scorer mode $d$, reference $b$, and pinned scorer identity $\sigma$. The complete record has the form
\[
\mathcal E(q)=\bigl(I(q),\,o(q),\,\mathcal S_\sigma(d,b,o(q))\bigr).
\]
With a fixed reset and execution identity $\epsilon$, a post-render key $(x,\epsilon,m(q))$ is sound if task identity $x$ fixes $(d,b)$ and $(x,m(q))$ determines $I(q)$. It can restore the complete record after the request has been rendered. A separate scorer cache needs only $(\sigma,d,b,o(q))$. It can share feedback across different requests whose scoring inputs agree, provided the evaluator assembles the record with the current $I(q)$. Section~\ref{sec:boundaryreplay} tests both controls. Equality of actor output alone leaves the current reflection inputs undetermined.
\end{latestrevision}
\end{revision}

\begin{revision}
A full-candidate key includes all candidate components alongside the task, execution, and state identities. Suppose the projected key is a deterministic function of that full key. On a fixed stream of cacheable records with empty caches, equal LRU capacity $J$, and stable identities, every full-key hit is also a projected-key hit. For a repeated full key, the last occurrence of its projected key is at least as recent. The number of distinct intervening projected keys is no larger than the number of distinct full keys since the last full-key occurrence. A full-key hit has fewer than $J$ such intervening keys, so the projected key is also resident. The additional hit count depends on the stream and the validity of the projection.
\end{revision}

\section{Dependency-Projected Evaluation Procedure}\label{sec:certificate}\label{sec:mechanism}

DPFR caches the complete record produced by execution, scoring, and evidence assembly. The service checks for a reusable record before rendering the task request. A hit is therefore permitted only when two boundaries are justified: the restricted renderer must identify the candidate and context dependencies, and the downstream evaluator must declare the resources and state that can affect the resulting record. The resulting key is conservative with respect to these dependencies. If either boundary is unsupported, the task follows the fresh-evaluation path.

\Needspace{9\baselineskip}
\subsection{System Architecture and Working Procedure}

\begin{figure}[!htbp]
\centering
\includegraphics[width=\linewidth]{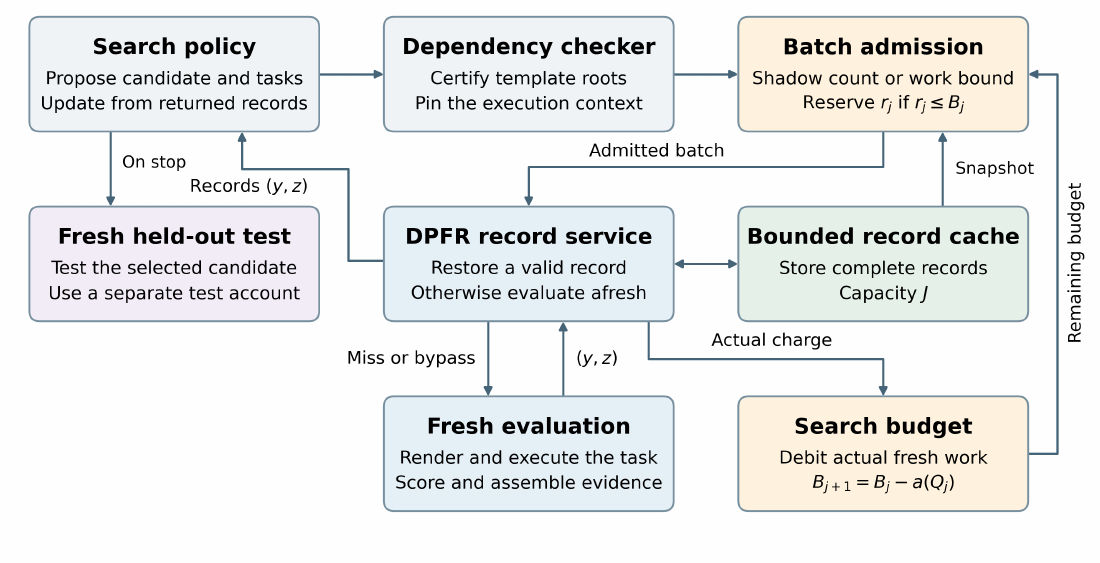}
\caption{DPFR system architecture. Batch admission reserves fresh work, and the record service returns complete evaluation records to the search policy. Actual fresh charges update the search budget. The selected candidate is evaluated in a separate held-out test.}
\label{fig:systemblock}
\end{figure}

Figure~\ref{fig:systemblock} shows how the search policy, admission controller, and evaluator exchange batches, records, and charges. For each proposed batch, the dependency checker identifies the relevant template inputs and the service pins the declared resources and starting state. Admission uses a cache snapshot to reserve fresh work when the transitions can be predicted. Otherwise it uses a conservative work bound (Algorithm~\ref{alg:admit}). A valid hit restores a complete record at zero fresh charge. A miss or unsupported case goes to the evaluator, which renders the request, runs the model or tools, and assembles the scored record $(y,z)$. Only eligible fresh records enter the cache. The policy uses the returned batch for selection and reflection. The budget ledger debits the actual fresh charge according to \eqref{eq:serviceproblem}.

\begin{figure}[p]
\centering\revisioncolor
\includegraphics[pagebox=cropbox,width=\linewidth,height=.78\textheight,keepaspectratio]{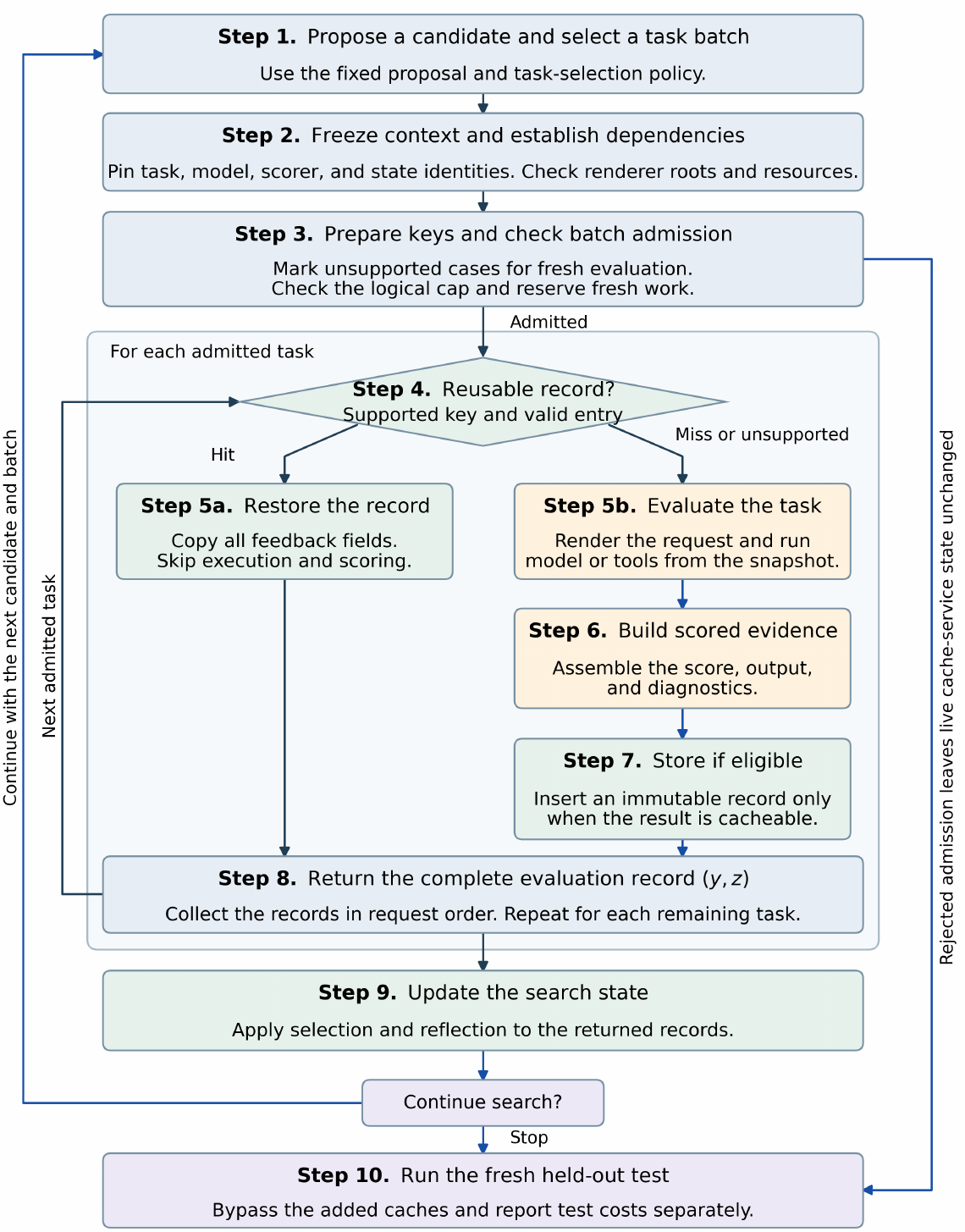}
\caption{DPFR working procedure. Every completed fresh evaluation assembles scored evidence, and storage depends on cache eligibility. Both paths return the complete record. The inner loop processes the admitted tasks, and the outer loop continues the search.}
\label{fig:architecture}
\end{figure}

Figure~\ref{fig:architecture} gives the order of operations within an admitted batch and shows how the search loop proceeds to fresh held-out testing.

Steps 1--3 establish the inputs on which a reuse decision depends. The candidate, task, execution identity, and relevant state are frozen for the batch. The renderer certificate and downstream resource declarations determine whether a supported dependency projection can be constructed. Unsupported templates or unjustified execution boundaries are marked for fresh evaluation rather than assigned an optimistic key. The batch is then checked against the applicable logical-case limit and, when a fresh-execution budget is active, an appropriate reservation is calculated using Algorithm~\ref{alg:admit}. Exact shadow simulation is available only when the relevant cache transitions can be predicted; otherwise the service reserves a conservative upper bound. A rejected batch leaves the live cache, evaluation counters, and eviction randomness unchanged.

Steps 4--8 process each admitted task. On path 5a, a valid key match restores a copy of the stored record, including all fields visible to selection and reflection. The task therefore incurs neither a new task execution nor a new scoring operation. On path 5b, a miss or unsupported dependency boundary triggers fresh evaluation, followed by evidence assembly and conditional storage. Both paths return the same record interface to the optimizer. This distinction is important when exact-request caching is also enabled: a fresh task evaluation can still be served partly by the request cache, so a task-cache miss does not necessarily imply a new physical model generation.

Step 9 updates selection, the archive, and reflection before the next search iteration. Cache diagnostics are not used to guide the same-policy comparison; otherwise the cache mechanism would become an additional search signal. At termination, step 10 evaluates the selected candidate through fresh held-out calls that bypass the added caches. Held-out costs are reported separately, and the reference remains inside the scorer rather than being exposed to the candidate or executor.

\subsection{Restricted Dependency Checker}

The prototype certifies a deliberately narrow rendering boundary. It does not infer arbitrary dependencies of an evaluator, tool, or agent. A candidate is represented as a dictionary of instruction strings. Context values are restricted to exact JSON primitives, lists, and string-keyed dictionaries. Custom Python objects, non-finite floating-point values, and objects with hidden getters are rejected. Each context is copied through canonical JSON before rendering. The caller must use that same immutable snapshot for key construction and rendering; otherwise the dependency check and the actual request may refer to different inputs.

The checker parses a Jinja2 template and collects every undeclared external root across all branches \cite{jinja}. It rejects calls, imports, includes, inheritance, macros, attribute and item access, assignments, custom tests, and filters outside a fixed deterministic whitelist. The rendering environment has empty globals, strict undefined-value handling, and a pinned configuration. These restrictions remove constructs whose behavior could depend on external calls, object-mediated access, or untracked environment state. A template outside the accepted subset must bypass projected reuse or be handled by a full-context evaluator whose execution boundary is independently justified. A full-context key alone is not sufficient to make external effects deterministic.

The certificate records the template digest, Jinja2 version, configuration schema, and ordered set of external roots. The render key includes these identities, the namespace, and a tagged presence/value pair for each root. The presence tag distinguishes a missing value from an explicitly supplied null value. Roots referenced only in an unselected branch are retained as well, because the checker does not rely on the current branch to define the dependency set. This conservative choice can reduce the hit rate, but avoids omitting a dependency merely because its branch is inactive for one particular context.

\begin{lemma}[Restricted render noninterference]\label{lem:render}
For a template accepted by the checker and two accepted JSON contexts equal on all external roots, rendering returns the same text, or fails with the same undefined-value or arithmetic condition, under the fixed engine configuration.
\end{lemma}
\begin{proof}
Proceed by structural induction over the accepted syntax. Literals and external names have equal values. Deterministic operators and whitelisted filters preserve equality of their arguments. Equal branch conditions select the same body. Equal loop iterables induce equal local bindings in the same order; induction applies within each iteration. The remaining accepted text and concatenation nodes preserve equality. Rejected constructs exclude external calls and object-mediated access that would require further state assumptions.
\end{proof}

This is a source-level argument for the accepted syntax, not a machine-checked proof of Jinja2 or of the dependency-analysis implementation. The lemma establishes noninterference at the rendering boundary: equal certified roots produce equal rendered requests, subject to the fixed engine configuration. It does not establish equality of model responses, tool outcomes, scorer outputs, or world-state transitions. Those downstream dependencies must be covered by the execution identities and resource declarations used by the task key.

\subsection{Canonical Evaluation Procedure}

Algorithm~\ref{alg:record} specifies where the reuse decision occurs and what a hit returns. The immutable snapshot used to construct the key must also be used for fresh rendering and execution. This requirement prevents a time-of-check/time-of-use discrepancy in which a key is computed from one context but the evaluator consumes another. Unsupported syntax or an unjustified state boundary bypasses task reuse. A cache entry stores the complete record, and a hit returns a copy so that subsequent optimizer or reflection operations cannot mutate the retained value.

\begin{algorithm}[!htbp]
\caption{Dependency-projected task-record service}\label{alg:record}
\begin{algorithmic}[1]
\Require Candidate $g$, task $x$, immutable relevant state $w$, execution identity $\epsilon$, cache $C$
\State Establish the renderer certificate and downstream dependency boundary
\If{the boundary is unsupported or unjustified}
  \State Execute the task afresh under the declared state boundary
  \State \Return its complete record and fresh-execution charge
\EndIf
\State Construct $K$ from $x$, $\epsilon$ and the justified projection of the snapshot
\If{$K\in C$}
  \State \Return a copy of $C[K]$ with zero fresh-execution charge
\EndIf
\State Render, execute and score using the same snapshot
\State Assemble all selection- and reflection-visible evidence
\If{execution completed as a cacheable record}
  \State Store an immutable record and its resource memberships under $K$
\EndIf
\State \Return the record and its fresh-execution charge
\end{algorithmic}
\end{algorithm}

\begin{revision}
The algorithm is evidence-exact only under the validity conditions established in Section~\ref{sec:validity}. Under those conditions, a hit returns the complete record justified by its key; a miss performs fresh evaluation and assembles the record from the frozen snapshot. An execution that does not complete as a cacheable record is not inserted. In particular, the algorithm does not turn an unsupported dependency boundary into a reusable record by assigning it a broader key. The fresh path preserves evaluation semantics without claiming that the unsupported case can be memoized.
\end{revision}

\subsection{Resource Identities and Selective Invalidation}

The renderer identifies candidate and context roots, but it cannot determine every dependency of a downstream evaluator on tools, models, scorers, or world state. Let $R_x$ denote a conservative, explicitly declared resource set for the evaluator associated with task $x$, and let $\nu_r$ identify the semantics or version of resource $r$. An implementation may construct the task key as
\begin{equation}
 K_x=\operatorname{hash}\bigl(x,\epsilon_0,g|_{D_x},\{(r,\nu_r):r\in R_x\}\bigr),
 \label{eq:resourcekey}
\end{equation}
where $\epsilon_0$ contains mandatory shared identities. The projection $g|_{D_x}$ captures the candidate components that affect the task, while the resource pairs capture the declared downstream dependencies. A change to an engine, model, scorer, or evidence schema must therefore change the identity of every record that depends on it. When the resource set cannot be justified, a full-environment fingerprint is the conservative fallback. Such a fallback may reduce reuse across environment changes; it cannot justify treating a changed resource as irrelevant.

An inverted index maps each resource to the records that declare membership in it. For a changed resource set $\Delta$, eager invalidation removes the union
\[
\bigcup_{r\in\Delta}\operatorname{Index}(r).
\]
Records outside this union retain their declared resource versions and, together with the renderer argument and deterministic execution boundary, remain eligible for reuse. Eager deletion is not itself the equality criterion. If keys include resource versions, a changed relevant resource produces a different key even when old records have not yet been pruned. Eager invalidation instead controls retention and memory use by removing records that can no longer match the current resource identities. Neither versioning nor pruning is sound if a relevant resource is omitted or its semantics change without a corresponding identity change.

\subsection{Batch Admission under a Fresh Budget}
\label{sec:admission}

A batch must be shown to fit the remaining fresh-work budget before it is allowed to change live cache state. Counting only keys absent at batch start is insufficient when storage is bounded or when a fresh result may not be retained. For example, a capacity-one LRU cache initially holding $A$ needs two executions for the access sequence $B,A$: inserting $B$ evicts $A$, so the second request is also a miss. A different failure occurs when a missing key $U$ is requested twice and the first execution does not produce a cacheable record. A simulation that assumes the first result will be inserted predicts one fresh execution, whereas the actual sequence $U,U$ requires two. Unsupported cases that are known in advance must be treated as fresh bypasses; uncertain outcomes must not be assumed to create future hits.

Algorithm~\ref{alg:admit} uses an exact shadow count only when the batch identities and all transitions affecting cache membership, bypass, cacheability, and retention are justified before execution. The shadow state includes membership, retention order, and eviction randomness. If any transition depends on an outcome that cannot be predicted before the batch runs, the service instead reserves $\sum_i u_i$, where $u_i$ is an upper bound on the charged fresh work of request $q_i$. For the base service, which attempts each task at most once, $u_i=1$ is sufficient. Bounded retries or confirmation draws require correspondingly larger bounds; an unbounded retry policy does not admit a finite reservation guarantee. Every started fresh attempt is charged, including an attempt that fails to produce a cacheable record. Only reservation that remains unspent is released.

\begin{algorithm}[!htbp]
\caption{Batch admission with an exact or conservative reservation}\label{alg:admit}
\begin{algorithmic}[1]
\Require Ordered batch $Q$, exclusive cache state $C$, fresh budget $B$, finite work bounds $u_i$
\State Retain immutable task and execution identities for the whole batch
\If{every hit, bypass, cacheability, insertion and retention transition is justified before execution}
  \State Copy membership, order and eviction RNG into shadow state $S$; $r\gets0$
  \For{each request $q_i$ in order}
    \State Simulate its hit or fresh path, including any justified insertion and eviction
    \State Add its charged fresh work to $r$
  \EndFor
\Else
  \State $r\gets\sum_i u_i$
\EndIf
\If{$r>B$}
  \State \Return reject without changing live cache state, evaluation counters or eviction RNG
\EndIf
\State Reserve $r$; serve $Q$ in order under the same identities and retention policy
\State Charge the actual fresh work $a\leq r$ and release the unused reservation $r-a$
\end{algorithmic}
\end{algorithm}

The exclusivity assumption is essential to exact shadow simulation. A second worker, concurrent insertion, or asynchronous invalidation can turn a predicted hit into a miss. Concurrent service therefore requires atomic budget reservations and either protected shadow transitions or work bounds that remain valid despite interference. The execution identities must also remain fixed throughout reservation and service; otherwise the predicted key sequence need not describe the requests that are actually evaluated. Finally, admission does not undo proposal randomness already consumed before the batch was submitted. The atomicity claim is restricted to the cache-service state, counters, and eviction randomness identified above.

\Needspace{10\baselineskip}
\begin{proposition}[Admission safety]\label{prop:admission}
Suppose the retained identities and live cache cannot change between reservation and service except through the admitted batch. In exact mode, suppose every shadow transition matches the live transition. In conservative mode, suppose $u_i$ bounds all charged fresh work of request $q_i$. Then an admitted batch cannot exceed its remaining fresh budget. Rejected admission changes neither live cache state, evaluation counters nor eviction RNG.
\end{proposition}
\begin{proof}
In exact mode, induction over the ordered requests gives equal shadow and live membership, retention order and eviction RNG state before each request. Equal transitions produce equal fresh charges, so the realized cost is $a=r$. In conservative mode, $a\leq\sum_i u_i=r$. Admission requires $r\leq B$, hence $a\leq B$ in both modes. Preflight operates only on copied state or the stated work bounds; rejection therefore has no live cache-service mutation.
\end{proof}

The implementation is accompanied by executable checks for bounded LRU, FIFO and random retention, exact versus conservative reservation, rejected-state preservation, and the two counterexamples above. The finite suite covers 37\,440 admitted, rejected, and zero-budget cases, with batches of up to four requests, capacities one and two, and three eviction seeds. No reservation or rejected-state violation is observed in this suite. These checks provide implementation evidence for the tested admission cases; they are not a proof for arbitrary cache policies, concurrent execution, or unbounded workloads, and they are separate from the retained workflow and physical-model experiments.

\subsection{Computational Cost and Scope of the Analysis}

Let $n$ be the template syntax size, $d$ the number of external roots, $b$ the number of bytes serialized into a key, and $e$ the size of a complete evaluation record. A traversal checks the accepted syntax and collects roots in $O(n)$ expected set-processing time; sorting the roots adds $O(d\log d)$. These are certificate-construction costs for a fixed template and need not be repeated for every task when the template identity is unchanged. Key serialization and hashing cost $O(b)$. An indexed lookup is expected $O(1)$ after hashing, while restoring a hit requires copying the record and therefore costs $O(e)$. A miss additionally incurs rendering, execution, scoring, and any storage work required for a cacheable result.

For $K$ retained records, payload storage grows with the serialized keys and complete evidence records. The reverse index adds storage for every declared resource membership. If a changed set $\Delta$ invalidates a union $U$ of records, eager deletion scans the affected index lists, removes the records, and cleans up their memberships under other resources. Its work is bounded by
\begin{equation}
 O\!\left(
 |\Delta|
 +\sum_{r\in\Delta}|\operatorname{Index}(r)|
 +|U|
 +\sum_{v\in U}|R_v|
 \right).
\end{equation}
The $|U|$ term accounts for deleting the affected records, while the final term accounts for removing their remaining resource memberships. A shadow-admission implementation that copies all cache descriptors requires $O(K)$ additional descriptor space, followed by the ordered batch simulation. More persistent data structures could reduce the copying cost, but no such improvement is measured here.

These bounds describe the specified operations rather than a measured end-to-end speedup. Their practical importance depends on the relative costs of fresh evaluation, key construction, evidence copying, storage, and invalidation. Large records, cheap evaluators, or frequent resource changes can make cache service a poor trade-off even when the number of fresh evaluations decreases. The reported overhead measurements cover only the components specified in the experimental protocol; they do not establish a complete accounting of persistence, invalidation, rendering, scoring, or peak memory. The measured scope is discussed further in Section~\ref{sec:overhead}.

\subsection{Worked Example: Keys, Records and Execution Charges}
\label{sec:worked}

This constructed example instantiates Fig.~\ref{fig:architecture} with a pure arithmetic executor. It makes the projection, record contents, admission decisions, and fresh-work charges explicit; it is not an LLM experiment. A candidate is represented as $g_i=(g_a^{(i)},g_s^{(i)})$, where $g_a^{(i)}$ is an arithmetic instruction and $g_s^{(i)}$ is a sentiment-instruction tag that the evaluator does not read. The development task $x_{\rm dev}$ asks for the sum of the public integers $(2,3)$. Its reference value, $5$, is used by the scorer but is not exposed to the executor. The executor follows the arithmetic instruction: \texttt{add} returns \texttt{"5"}, \texttt{multiply} returns \texttt{"6"}, and \texttt{subtract} would return \texttt{"-1"}.

Let $o$ denote the output text, $\widehat a$ its parsed integer, and $e=|\widehat a-5|$ the absolute error. The fitness is $y=\mathbf 1\{e=0\}$. The evidence is $z=(o,\widehat a,e,f)$, where $f$ is \texttt{correct} when $e=0$ and \texttt{check} otherwise. The two executed instruction types therefore produce
\[
\mathcal E_+=(1,(\texttt{"5"},5,0,\texttt{correct})),\qquad
\mathcal E_-=(0,(\texttt{"6"},6,1,\texttt{check})).
\]
These tuples contain the complete record returned by this evaluator. Because no field of the record reads $g_s$, changing that tag cannot change the record under the fixed evaluator and state boundary.

The task identity binds the input and reference. Let $\epsilon_0$ bind the renderer, pure executor, scorer, and evidence schema, and let $w_0$ identify the reset state. All these identities remain fixed throughout the example. The key payload and its hash are
\[
K_i^\circ=(x_{\rm dev},\epsilon_0,w_0,g_a^{(i)}),\qquad
K_i=\operatorname{hash}(K_i^\circ).
\]
Write $K_{\rm add}$, $K_{\rm mul}$, and $K_{\rm sub}$ for the three distinct keys, under the no-collision assumption. Thus $g_0$, $g_1$, and $g_3$ share $K_{\rm add}$ even though their sentiment tags differ. This is reuse based on equality of the declared computation dependencies, not semantic similarity between candidates.

Initially, the cache is empty, its capacity is two records, and the fresh search allowance is $B_0=2$. Every executor result in this example is cacheable. Each attempt contains one development task, so the exact fresh-work reservation for attempt $i$ is
\[
r_i=\mathbf 1\{K_i\notin C_i\}.
\]
If $r_i\leq B_i$, admission serves the attempt and charges $a_i=r_i$; otherwise it rejects before execution and charges $a_i=0$. The remaining budget is updated as $B_{i+1}=B_i-a_i$. The fixed proposal order is shown in Table~\ref{tab:worked}; only a strict fitness improvement replaces the parent. The request cache is disabled for this trace so that the task-cache behavior can be inspected directly.

\begin{enumerate}[label=\textbf{Step \arabic*:},leftmargin=4.5em]
\item Propose $g_0=(\texttt{add},\texttt{plain})$ and select $x_{\rm dev}$.
\item Freeze the task, $\epsilon_0$, and $w_0$. The defined executor and scorer establish that $g_s$ is outside the record's dependency set.
\item Construct $K_{\rm add}$. Since the cache is empty, $r_0=1\leq B_0=2$; admission reserves one fresh execution.
\item Look up $K_{\rm add}$ and obtain a miss.
\item Take path 5b and execute \texttt{add} on $(2,3)$, producing \texttt{"5"}.
\item Parse the output, obtain $\widehat a=5$ and $e=0$, and assemble the complete record $\mathcal E_+$.
\item Store an immutable copy of $\mathcal E_+$ under $K_{\rm add}$ with its resource memberships. The resulting state is $C_1=\{K_{\rm add}\}$ and $B_1=1$.
\item Return a separate copy to the optimizer. Subsequent changes to that copy cannot mutate the stored record.
\item Process the remaining attempts. Candidate $g_1$ hits $K_{\rm add}$ and restores $\mathcal E_+$. Candidate $g_2$ changes the relevant arithmetic instruction, misses under $K_{\rm mul}$, and produces $\mathcal E_-$. Candidate $g_3$ returns to $K_{\rm add}$ and restores $\mathcal E_+$, even though the remaining fresh budget is zero. The final candidate $g_4$ requires the absent key $K_{\rm sub}$ and is rejected before execution. The ties and lower fitness do not replace $g_0$.
\item Test the selected \texttt{add} instruction on held-out public input $(4,7)$. A fresh call bypasses the added caches and returns \texttt{"11"}; the private test reference is $11$. This executor and scorer call belongs to the separate test account.
\end{enumerate}

\begin{figure}[!htbp]
\centering
\includegraphics[width=\linewidth]{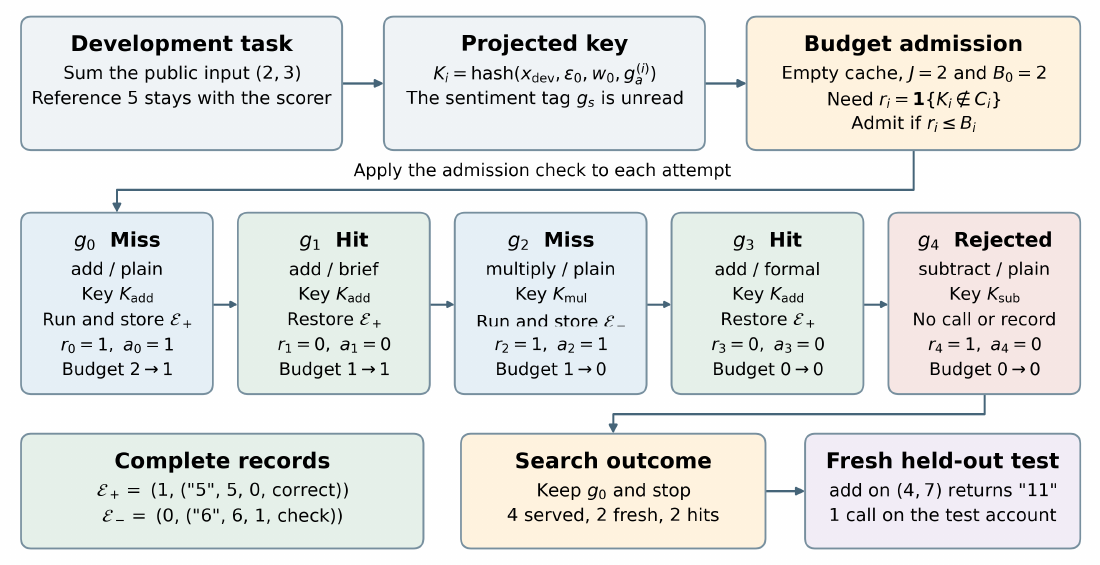}
\caption[Worked DPFR trace for the deterministic arithmetic task]{%
Worked DPFR trace for the deterministic arithmetic task.
For each attempt, the diagram shows the cache key, the fresh work
required for admission $r_i$, the fresh work charged $a_i$, and the
remaining budget before and after the attempt. The selected candidate
is evaluated on the held-out input $(4,7)$, and the test execution is
charged separately. A step-by-step demonstration of DPFR is available at
{\hypersetup{urlcolor=blue!60!black}%
\url{https://www.youtube.com/watch?v=uCNlusyCYoc}}.}
\label{fig:workedtrace}
\end{figure}

\begin{table}[!htbp]\centering\small
\caption{Constructed trace with a fresh allowance of two. $r_i$ is the required admission bound, $a_i$ is charged work, and $B_{i+1}$ is the allowance after the attempt. A rejected attempt spends zero and returns no record. The input, reference and execution identities are fixed; no values are measured LLM results.}\label{tab:worked}
\begin{tabularx}{\linewidth}{l l l Y c c c}\toprule
Candidate & $g_a/g_s$ & Key & Service & $r_i/a_i$ & $B_{i+1}$ & Record\\\midrule
$g_0$ & add/plain & $K_{\rm add}$ & Miss: execute and store & 1/1 & 1 & $\mathcal E_+$\\
$g_1$ & add/brief & $K_{\rm add}$ & Hit: restore full record & 0/0 & 1 & $\mathcal E_+$\\
$g_2$ & multiply/plain & $K_{\rm mul}$ & Miss: relevant edit & 1/1 & 0 & $\mathcal E_-$\\
$g_3$ & add/formal & $K_{\rm add}$ & Hit at zero allowance & 0/0 & 0 & $\mathcal E_+$\\
$g_4$ & subtract/plain & $K_{\rm sub}$ & Reject before execution & 1/0 & 0 & --\\\bottomrule
\end{tabularx}
\end{table}

Figure~\ref{fig:workedtrace} links the attempts in Table~\ref{tab:worked} to the budget updates. The first \texttt{add} and \texttt{multiply} attempts each spend one execution and leave their complete records in the cache. At zero remaining budget, $g_3$ still restores $\mathcal E_+$ because $r_3=0$. The absent key $K_{\rm sub}$ requires $r_4=1$, so $g_4$ is rejected before evaluation and the cache and budget are preserved. The five attempts give four admitted requests, two hits, and two fresh search executions.

For the four admitted requests, \eqref{eq:twoclocks} gives $N_{\rm log}=4$ and $N_{\rm fresh}=2$. Table~\ref{tab:worked} indexes all attempts by $i$, whereas the logical index advances only after admission. Starting from an empty cache, the first occurrence of each distinct task key in this trace requires a fresh evaluation under the admissible actions in Problem~\ref{prob:reuse}. The two distinct keys that are admitted, $K_{\rm add}$ and $K_{\rm mul}$, therefore require at least two fresh evaluations. Capacity $J=2$ is sufficient to attain that lower bound for this trace. This is a trace-specific result, not a claim that the same capacity is optimal under other request sequences or retention policies.

A separate fixed-stream comparison isolates the call-count implications of the two cache layers. Allow each control to complete the same four-request logical stream with a nonbinding fresh-work allowance. The executor/scorer call counts are $(4,4)$ without caching, $(2,4)$ with exact-request caching, and $(2,2)$ with task-level reuse. The three \texttt{add} requests are identical at the executor boundary, so exact-request caching avoids their repeated actor generations while still allowing each task to be scored. Task-level reuse also restores the prior complete record and therefore skips the repeated scoring operations. Fresh held-out testing adds $(1,1)$ to each account. These counts compare costs on a fixed stream; they do not imply improved answer quality under equal fresh budgets.

Two counterexamples delimit the projection. First, if the evidence also exposed $g_s$, the records for $g_0$ and $g_1$ would differ, and the narrower key would be invalid. Second, the counterfactual \texttt{subtract} result would have the same scalar fitness as \texttt{multiply}, but a different output, parsed value, and error: \texttt{"-1"} and six rather than \texttt{"6"} and one. A score-only key would therefore merge distinct complete records. This counterfactual is not an executed search request. Finally, changing the scorer identity changes the task key through $\epsilon_0$, preventing a record produced under one scoring contract from being reused under another. 

\section{Experimental Evaluation}
\label{sec:evaluation}

\subsection{Experimental Methodology}
\label{sec:experimental}
\label{sec:synthetic}

\subsubsection{Tasks, Search, and Controls}

The deterministic workflow benchmark contains 12 integer-transforming tools. Each candidate comprises 24 genes and specifies one of four input adapters and one of four output adapters for each tool. A task executes between one and three tools from a reset integer state. A compatible adapter pair produces the expected transformed value; an incompatible pair produces a failure diagnostic identifying the affected gene. The task-visible set contains the tools actually executed and zero to two distractor tools. This construction makes the dependencies explicit and independently inspectable. It also creates a substantially simpler repair landscape than natural-language prompt optimization, a limitation considered when interpreting the results.

For each seed, training, validation, and test tasks are drawn from disjoint pools containing 48, 24, and 160 tasks, respectively. The evolutionary population contains eight candidates. Selection uses size-three tournaments, tool-block crossover occurs with probability 0.30, and mutation changes one or two genes, using failure-directed mutation when a diagnostic is available. Each of six epochs samples eight training tasks and 12 validation tasks. Validation selection considers up to the five most recently archived candidates and includes the current best when it is otherwise absent. Final held-out scores use all 160 test cases and true scoring. Earlier epoch diagnostics use the first 40 test cases; these diagnostics are reported for analysis and do not influence the search.

Six contract-change regimes vary the extent and pattern of dependency changes. Local drift changes one tool per epoch; distributed drift changes three; global drift changes all 12. Recurring drift alternates between two environments. Cascading drift changes a tool with a possible neighboring change, while sparse drift introduces occasional single-tool changes. The main study uses seeds 1000--1063 and allows at most 512 fresh search executions per epoch, subject to a maximum of 1024 proposal attempts. Setup and validation selection are outside this search budget and are accounted for separately.

The controls isolate different aspects of reuse and search. FullEA and FullHill execute every requested case. DPFR-EA changes only the evaluation-cache service. CandidateEA keys an entire candidate, LRUEA limits exact-record retention to 256 entries, and OracleEA uses the executed plan as its known dependency set. FlushEA is a sound exact-cache control that clears retained entries when the environment changes. StaleEA omits changing contract identities, while TaskOnlyEA omits the candidate identity; these two methods are intentional invalid-key controls. DPFR-CovEA restricts mutation to tools represented in the minibatch and therefore changes the search policy as well as cache service. DPFR-Hill applies reuse to the hill climber. All methods receive the same diagnostic interface. An additional full evaluator uses a nonbinding budget of $10^9$ executions while retaining the same proposal cap.

A second study fixes the number of logical cases at 1024 per epoch and uses 32 seeds, 5000--5031. Its purpose is to test whether same-policy cache variants reproduce full evaluation when saved executions cannot be converted into additional logical work. The coverage-biased variant changes the search policy and is not required to satisfy that same-policy comparison.

\subsubsection{Statistics and Physical Accounting}

The experimental unit is the seed within a regime. The principal outcome is final-epoch held-out success. We report paired differences with 10\,000-draw percentile bootstrap intervals, signed-rank tests \cite{wilcoxon}, and Holm correction \cite{holm}. The deterministic comparison family contains 11 method comparisons across six regimes, giving 66 tests. Section~\ref{sec:workflowstatistics} specifies the complete family and reports sign-flip sensitivity checks, wins/ties/losses, and effect sizes. A 90\% bootstrap interval contained within $[-m,m]$ is used as an exploratory interval criterion; it is not a computed two-one-sided-tests (TOST) $p$-value. We report margins $m=0.02$, $0.05$, and $0.10$, together with bootstrap-seed sensitivity. Failure to reject a difference is not evidence of equivalence.

The experimental archive contains \RevisedRows{} deterministic epoch records after two accounting defects were addressed. First, deterministic task-cache hits now bypass the evaluator entirely, so a hit incurs no hidden evaluator call. Second, bounded-cache batch admission accounts for intervening evictions rather than estimating fresh work solely from the cache state at batch start. In all regenerated deterministic rows, physical search executions equal charged fresh executions, and no search-budget violation is observed. The bounded-cache correction changes some resource counts but leaves the selected genomes and held-out scores unchanged relative to the supplied reference CSVs. All reported timings refer to the corrected implementation.

\subsubsection{Costs Outside Search and Batch Admission}

The per-epoch execution budget applies to search, not to every evaluation performed during an experiment. Setup evaluates the eight initial candidates on eight training cases. Validation selection evaluates recent candidates on a disjoint batch of 12 validation cases. Independent reporting then scores the selected candidate on that validation batch, all 48 training cases, and either the first 40 test cases in epochs one to five or all 160 test cases in the final epoch. Reporting uses true scoring, and its outcomes do not steer the search. Validation may populate the shared cache according to the method's policy. Consequently, a reduction in charged search executions is not equivalent to the same percentage reduction in total experimental work.

Batch admission follows Algorithm~\ref{alg:admit}. A batch is admitted only after its fresh-work reservation has been established. Rejected batches leave live cache-service state unchanged. The accounting distinguishes the reservation from the realized charge: unused reserved work is released, while every started fresh execution is charged.

True-score checks in the stochastic experiments are charged to a separate diagnostic account. They are not treated as free search evaluations. Reference reconciliation identifies each row by method, regime, seed, and epoch. All deterministic reference fields agree apart from timing and the corrected or additional resource counters.

The main grid contains 3840 runs. The equal-logical grid contains 1152 runs, while the unbounded and flush controls contain 384 runs each. Together, these grids yield 34\,560 epoch records. The additional common-task repair study uses separate seeds and its own task-coupling protocol. These deterministic controlled executions make no LLM calls.

\label{sec:models}
\subsubsection{Physical Models, Data, and Search Protocols}

The physical-model experiments use official GEPA 0.1.4 with publisher-provided quantized model files and llama-cpp-python 0.3.36 \cite{gepaSoftware,llamaCpp}. The original local pilot uses Qwen3-4B and Phi-3-mini \cite{qwenCard,phiCard}. The expanded comparison adds Qwen2.5-1.5B-Instruct and SmolLM2-1.7B-Instruct \cite{qwen25Card,smolCard}. Section~\ref{sec:identities} records the immutable model revisions and weight hashes. The physical campaign is distinct from the retrospective replay of the historical ToolSandbox archive; no historical ToolSandbox response is imported as a model generation in these experiments. Within-run request-cache hits, where enabled, reuse requests generated earlier in the same run.

The initial pilot, Qwen3 follow-up, and two additional-model replications form the retained physical campaign. The reported record audit was conducted on this campaign. The present formal and editorial revision adds no physical model runs. The retained campaign and the retrospective ToolSandbox replay are therefore separate evidence sources.

The three evaluation domains are SST-2 sentiment classification \cite{sst}, AG News classification \cite{agnews}, and GSM8K arithmetic \cite{gsm8k}. The initial frozen split contains 24 training, 12 validation, and 24 held-out examples, balanced across domains. The follow-up split retains the same training and validation counts and uses 48 held-out examples. Its 84 text identities have no exact overlap with the 60 identities in the initial split. Both splits apply public input-length rules and salted-hash ordering, with class balancing for classification. Inputs are restricted to 10--900 characters, and no model output determines whether an example is included. 

Table~\ref{tab:split} gives the initial allocation by domain. Each domain supplies eight held-out cases and therefore contributes one third of the pooled initial test score.

\begin{table}[!htbp]\centering\footnotesize
\caption{Frozen prospective subset. Train and validation are disjoint official training records. Held-out sentiment uses the official labeled validation split; topic and arithmetic use official test splits.}\label{tab:split}
\begin{adjustbox}{max width=\linewidth}
\begin{tabular}{lrrr}\toprule
Domain & Train & Validation & Test\\\midrule
sentiment & 8 & 4 & 8\\
topic & 8 & 4 & 8\\
arithmetic & 8 & 4 & 8\\
\bottomrule\end{tabular}
\end{adjustbox}\end{table}

Each candidate contains one instruction for each domain. A certified template renders the relevant instruction together with the public question. The common starting instruction is \textit{``Read the task carefully and give the correct answer in the requested form.''} The wrapper already specifies valid classification labels or the required numerical answer format. Actor prompts do not receive reference answers. Training references are used in reflection feedback, validation scores are used for candidate selection, and held-out references remain inside the scorer.

GEPA uses Pareto parent selection, round-robin component revision, no merging, six proposal attempts, and a 256-logical-case safety cap. In the initial pilot, each reflection minibatch samples one training case per domain. The classification, arithmetic, and reflection token caps are 16, 96, and 256, respectively. The follow-up and added-model runs sample two training cases per domain and use caps of 32, 384, and 512 tokens. These protocol settings were recorded before the corresponding comparative inference. Truncations that occurred under these settings remain in the reported results.

The actor and reflector use the same model, greedy decoding, decoding seed 17, batch size 256, and a 4096-token context. Fresh requests reset the KV context. Qwen and SmolLM2 use ChatML; Qwen3 receives an empty closed thinking block, while Phi uses its published role delimiters. The reflector is instructed to return a transferable instruction in a fenced code block, with a limit of 80 words in the initial pilot and 140 words in the follow-up. It is also instructed not to copy feedback records. These are prompt instructions rather than hard post-generation constraints, so violations remain part of the observed results. Evolved instructions may encode information learned from training examples. Greedy decoding and a fixed decoding seed make the protocol more controlled, but do not prove universal determinism across backends or machines.

The initial pilot uses optimizer seeds 0 and 1 for the native/task pairs, with request/both controls at seed 0. The Qwen3 follow-up uses one optimizer seed and four cache arms. Each added model uses native/task pairs at seeds 0 and 1, with request/both controls at seed 0. Only the Qwen3 follow-up and the two added models share the 48-case test split and output settings. Phi results belong to the earlier protocol and are not ranked directly against follow-up scores.

\paragraph{Model, Dataset, and Software Identities}
\label{sec:identities}

Table~\ref{tab:modelidentities} pins the quantized weight files. The repository revision and file hash identify the weights more precisely than the model name alone.

\begin{table}[!htbp]\centering\footnotesize
\caption{Publisher-provided model files used in the physical comparisons. Each weight file is checked against the pinned LFS SHA-256 before inference. Quantized model weights are not distributed with the source package.}
\label{tab:modelidentities}
\begin{adjustbox}{max width=\linewidth}
\begin{tabular}{p{.39\linewidth}p{.54\linewidth}}
\toprule
Model and file & Immutable identity\\
\midrule
\textbf{Qwen3-4B}\par
\path{Qwen/Qwen3-4B-GGUF}\par
\texttt{Qwen3-4B-Q4\_K\_M.gguf}
&
Revision: \hashid{bc640142c66e1fdd12af0bd68f40445458f3869b}\par
SHA-256: \hashid{7485fe6f11af29433bc51cab58009521f205840f5b4ae3a32fa7f92e8534fdf5}
\\
\textbf{Phi-3-mini}\par
\path{microsoft/Phi-3-mini-4k-instruct-gguf}\par
\texttt{Phi-3-mini-4k-instruct-q4.gguf}
&
Revision: \hashid{a64113399c2f6b8ad3e11c394733a2ddadaa7f33}\par
SHA-256: \hashid{8a83c7fb9049a9b2e92266fa7ad04933bb53aa1e85136b7b30f1b8000ff2edef}
\\
\textbf{Qwen2.5-1.5B}\par
\path{Qwen/Qwen2.5-1.5B-Instruct-GGUF}\par
\texttt{qwen2.5-1.5b-instruct-q4\_k\_m.gguf}
&
Revision: \hashid{91cad51170dc346986eccefdc2dd33a9da36ead9}\par
SHA-256: \hashid{6a1a2eb6d15622bf3c96857206351ba97e1af16c30d7a74ee38970e434e9407e}
\\
\textbf{SmolLM2-1.7B}\par
\path{HuggingFaceTB/SmolLM2-1.7B-Instruct-GGUF}\par
\texttt{smollm2-1.7b-instruct-q4\_k\_m.gguf}
&
Revision: \hashid{2d4a76a30b4af41ecd395c35725ac11688d4cfe4}\par
SHA-256: \hashid{decd2598bc2c8ed08c19adc3c8fdd461ee19ed5708679d1c54ef54a5a30d4f33}
\\
\bottomrule
\end{tabular}
\end{adjustbox}
\end{table}

Jinja2 is pinned to version 3.1.6 and GEPA to version 0.1.4. Each protocol record retains the Python and backend versions, platform, thread counts, source hashes, and complete run settings. These identities make it possible to associate each retained measurement with the software and data configuration under which it was produced.

The source dataset revisions are SST-2 \hashid{8d51e7e4887a4caaa95b3fbebbf53c0490b58bbb}, AG News \hashid{eb185aade064a813bc0b7f42de02595523103ca4}, and GSM8K \hashid{740312add88f781978c0658806c59bc2815b9866}. The initial split has SHA-256 \hashid{abff48f9dc384eb5eb3f0dcaa86cd00bdc77505f4b92d981e856bf19e03dd7f0}; the disjoint follow-up split has SHA-256 \hashid{c224028053faf6d1a1c55b7a9a8ae2fdd5e3b82fba4561abd0fc7d0df986b345}. Exact text overlaps between the splits are excluded. Selected examples retain their original official row identities and file hashes. Held-out sentiment examples come from the labeled validation split, whereas news and arithmetic use official test records. The added models reuse the existing follow-up split without changing any example after model evaluation.

\subsubsection{Cache Boundaries and Scoring}

Every experimental arm retains GEPA's native candidate cache. The \emph{native} arm adds no further cache; \emph{request} caches exact actor and reflection requests; \emph{task} caches complete scored records under the certified dependency projection; and \emph{both} combines the request and task caches. Each additional cache starts empty for its experimental cell. Request keys include model identity, messages, temperature, seed, token cap, context/protocol, and backend version. Task keys additionally include the task, reference/scorer identity, projected instruction, renderer certificate, and execution namespace. Stored task records contain generated text, normalized prediction, reference, score, and the inputs visible to reflection.

For sentiment and news, the scorer extracts the last valid label from lowercased alphabetic tokens. For arithmetic, it extracts the last signed decimal number, removes grouping commas, and accepts an absolute error no greater than $10^{-6}$. Unparsable outputs receive score zero. This normalization can accept explanatory answers and can misinterpret incomplete reasoning. Raw generated text and finish reasons are therefore retained so that the normalized score does not become the only available evidence.

Each selected instruction and the frozen instruction receive fresh held-out model calls that bypass both added caches. Repeated tests evaluate the same task identities and are not independent new tasks. The frozen instruction incurs no optimization cost. Search costs include actor and reflection generations; final held-out tests are accounted for separately.



\subsection{Comparative Results and Statistical Analysis}
\label{sec:results}

\subsubsection{Workflow Performance under a Fresh Budget}

\begin{table}[!htbp]\centering\footnotesize\setlength{\tabcolsep}{3pt}
\caption{Held-out success at the final epoch with a fresh budget of 512 per epoch (mean and standard deviation over 64 seeds). The last column is the final-epoch reduction in fresh evaluations relative to Full EA at the same budget.}\label{tab:main}
\begin{adjustbox}{max width=\linewidth}
\begin{tabular}{lcccccccc}\toprule
Method & Local & Distributed & Global & Recurring & Cascading & Sparse & Mean & \shortstack{Fresh red.\\(\%)}\\\midrule
Full EA & \shortstack{0.826\\(0.148)} & \shortstack{0.494\\(0.183)} & \shortstack{0.164\\(0.132)} & \shortstack{0.976\\(0.060)} & \shortstack{0.710\\(0.186)} & \shortstack{0.875\\(0.131)} & 0.674 & 0.0\\
Full hill & \shortstack{0.697\\(0.185)} & \shortstack{0.219\\(0.107)} & \shortstack{0.042\\(0.036)} & \shortstack{0.822\\(0.106)} & \shortstack{0.516\\(0.154)} & \shortstack{0.769\\(0.159)} & 0.511 & 0.0\\
DPFR-EA & \shortstack{0.779\\(0.140)} & \shortstack{0.679\\(0.148)} & \shortstack{0.553\\(0.163)} & \shortstack{0.981\\(0.050)} & \shortstack{0.757\\(0.157)} & \shortstack{0.859\\(0.118)} & 0.768 & 44.6\\
DPFR-CovEA & \shortstack{0.837\\(0.135)} & \shortstack{0.718\\(0.171)} & \shortstack{0.557\\(0.191)} & \shortstack{0.986\\(0.044)} & \shortstack{0.796\\(0.146)} & \shortstack{0.851\\(0.124)} & 0.791 & 34.1\\
DPFR-Hill & \shortstack{0.587\\(0.166)} & \shortstack{0.470\\(0.204)} & \shortstack{0.268\\(0.234)} & \shortstack{0.650\\(0.187)} & \shortstack{0.545\\(0.160)} & \shortstack{0.620\\(0.169)} & 0.523 & 11.7\\
Candidate only & \shortstack{0.812\\(0.141)} & \shortstack{0.541\\(0.218)} & \shortstack{0.167\\(0.145)} & \shortstack{0.977\\(0.064)} & \shortstack{0.747\\(0.160)} & \shortstack{0.885\\(0.119)} & 0.688 & 0.2\\
LRU (256) & \shortstack{0.775\\(0.149)} & \shortstack{0.702\\(0.151)} & \shortstack{0.544\\(0.132)} & \shortstack{0.984\\(0.048)} & \shortstack{0.780\\(0.155)} & \shortstack{0.875\\(0.119)} & 0.777 & 38.6\\
Oracle deps & \shortstack{0.792\\(0.142)} & \shortstack{0.673\\(0.154)} & \shortstack{0.559\\(0.168)} & \shortstack{0.983\\(0.048)} & \shortstack{0.762\\(0.158)} & \shortstack{0.856\\(0.128)} & 0.771 & 73.2\\
Stale key & \shortstack{0.569\\(0.163)} & \shortstack{0.328\\(0.191)} & \shortstack{0.147\\(0.182)} & \shortstack{0.854\\(0.124)} & \shortstack{0.499\\(0.212)} & \shortstack{0.736\\(0.156)} & 0.522 & 56.1\\
Task only & \shortstack{0.317\\(0.100)} & \shortstack{0.098\\(0.071)} & \shortstack{0.024\\(0.028)} & \shortstack{0.741\\(0.157)} & \shortstack{0.201\\(0.110)} & \shortstack{0.485\\(0.153)} & 0.311 & 99.5\\
\bottomrule\end{tabular}
\end{adjustbox}\end{table}

\begin{table}[!htbp]\centering\footnotesize
\caption{Coupled-path check (64 seeds per regime). A run is identical when its selected genomes, minibatch scores, and test successes agree in every epoch with unbounded full evaluation. Success is at the final epoch.}\label{tab:path}
\begin{adjustbox}{max width=\linewidth}
\begin{tabular}{lrr}\toprule
Regime & All epochs agree & Full EA (unbounded)\\\midrule
Local & 47/64 & 0.792\\
Distributed & 43/64 & 0.673\\
Global & 14/64 & 0.557\\
Recurring & 52/64 & 0.983\\
Cascading & 50/64 & 0.762\\
Sparse & 55/64 & 0.856\\
All & 261/384 & 0.770\\
\bottomrule\end{tabular}
\end{adjustbox}\end{table}

\begin{figure}[!htbp]
\centering
\includegraphics[width=.65\linewidth]{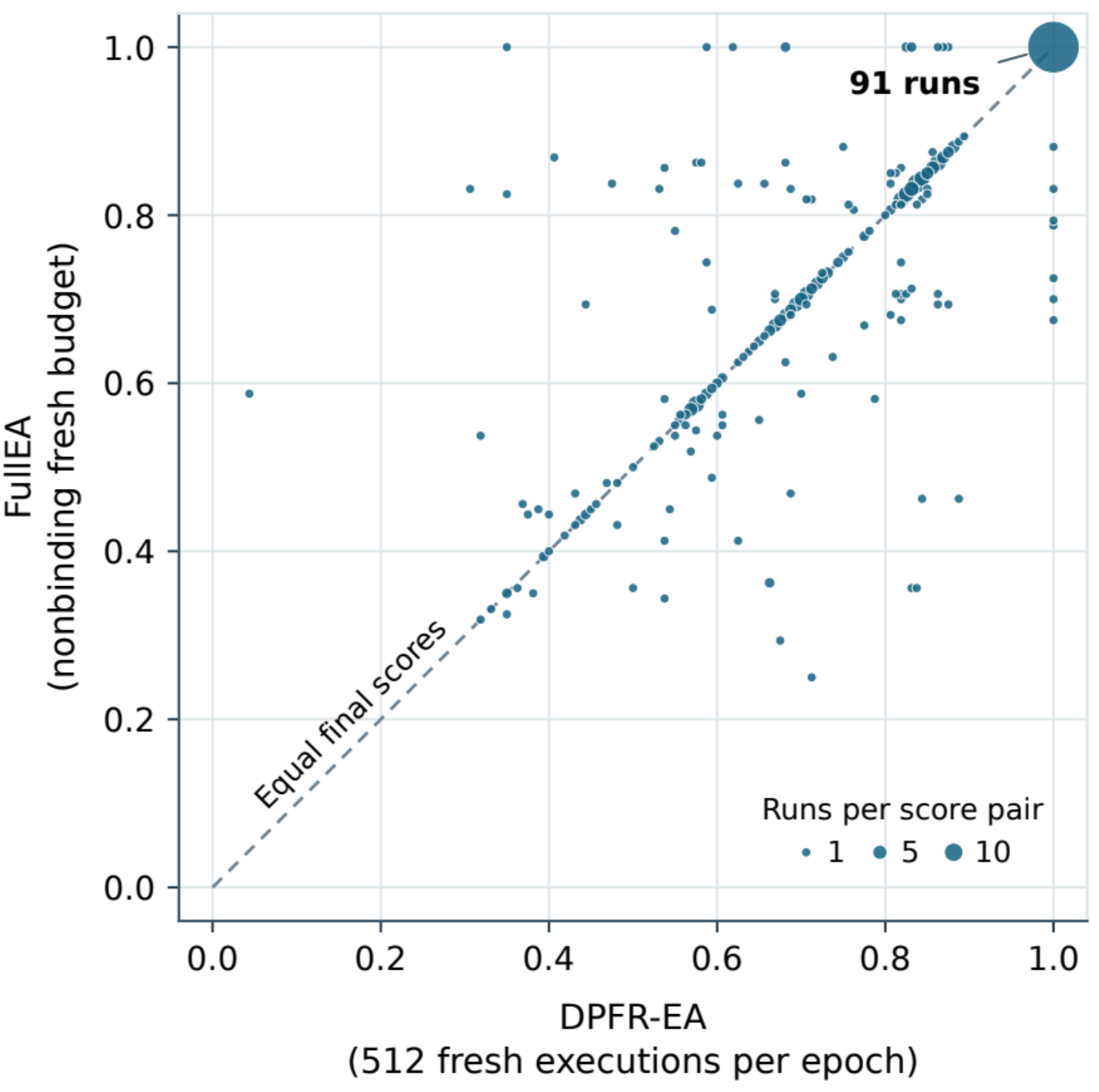}
\caption{Final held-out success for DPFR-EA and FullEA across 384 paired runs in six drift regimes. DPFR-EA had a cap of 512 fresh executions per epoch, while FullEA had a nonbinding budget. The dashed diagonal marks equal final scores, and marker size reflects how many runs share each score pair. Final scores tied in 276 pairs, including 91 where both methods scored 1.0. In 261 pairs, the selected genomes, minibatch scores, and held-out scores agreed at every epoch boundary.}
\label{fig:path}
\end{figure}

\begin{table}[!htbp]\centering\footnotesize
\caption{Exactness under a fixed logical budget (32 seeds, six regimes, six epochs; each row compared with full evaluation).}\label{tab:exactness}
\begin{adjustbox}{max width=\linewidth}
\begin{tabular}{lrrr}\toprule
Method & Max $|\Delta$ test$|$ & Identical genomes & Observations\\\midrule
DPFR-EA & 0.000 & 1152/1152 & 1152\\
CandidateEA & 0.000 & 1152/1152 & 1152\\
LRUEA & 0.000 & 1152/1152 & 1152\\
OracleEA & 0.000 & 1152/1152 & 1152\\
DPFR-CovEA & 0.650 & 313/1152 & 1152\\
\bottomrule\end{tabular}
\end{adjustbox}\end{table}

Under the fixed fresh-execution budget in Table~\ref{tab:main}, DPFR-EA improves final held-out success over FullEA by 0.185 in distributed drift and 0.390 in global drift. Both differences survive Holm correction across the 66-test family. The local, recurring, cascading, and sparse comparisons do not establish a corresponding general improvement. DPFR-CovEA achieves a higher overall mean, but it changes mutation as well as reuse; its results cannot isolate the effect of cache service.

TaskOnlyEA has the largest final-epoch reduction in fresh calls (99.5\%) and the lowest mean success (0.311). Omitting candidate identity saves work at the cost of assigning candidates records from other evaluations.

Figure~\ref{fig:path} pairs final scores against unbounded FullEA. Points on its diagonal indicate equal final scores. Table~\ref{tab:path} checks agreement at every epoch and records agreement in 14 of 64 global runs and 55 of 64 sparse runs. The unbounded control helps interpret the gains. DPFR-EA and unbounded FullEA select identical epoch-level trajectories in 261 of 384 paired runs. This includes all 246 runs that reach the proposal cap in every epoch. All 123 observed divergences occur in runs where the cached execution is fresh-budget-bound in at least one epoch. This pattern is consistent with the budget-preservation result: when the fresh budget does not constrain the search, reuse does not need to change the logical trajectory. The empirical check compares selected genomes, minibatch scores, and test scores at epoch boundaries. It does not record every internal synthetic transition and should not be interpreted as a complete trace-level audit.

Under the equal-logical-budget protocol in Table~\ref{tab:exactness}, DPFR-EA, CandidateEA, LRUEA, and OracleEA reproduce all 1152 selected-genome observations and held-out scores of FullEA. The coverage-biased policy agrees on 313 of the 1152 selected genomes, consistent with its different mutation rule. The coverage-biased policy does not satisfy this comparison. This experiment tests implementation agreement when saved executions cannot be converted into additional logical work; it is distinct from the improvement observed when the fresh-execution budget permits additional search.

DPFR-EA has no consistent advantage over FlushEA. Most reuse occurs within an epoch, so retaining unaffected records across contract changes contributes less than the total hit count might suggest. Section~\ref{sec:workflowstatistics} reports the resource and sensitivity breakdown. Approximate equality to unbounded evaluation also depends on the practical margin: distributed and global results satisfy the $0.05$ interval criterion but not the narrower $0.02$ criterion. These interval results describe sensitivity to the chosen margin; they do not establish exact trajectory equivalence in budget-bound runs.

\subsubsection{Complete Workflow Comparisons and Resource Use}
\label{sec:workflowstatistics}

The experimental unit remains the seed within a regime, with all epochs of a run grouped together. The 66-test deterministic family comprises DPFR-EA against budgeted FullEA, unbounded FullEA, LRUEA, OracleEA, CandidateEA, FlushEA, TaskOnlyEA, and StaleEA; DPFR-CovEA against FullEA; DPFR-Hill against FullHill; and FlushEA against FullEA. Paired percentile intervals use 10\,000 resamples and a fixed analysis seed. Signed-rank tests use the stated SciPy implementation and the \texttt{wilcox} treatment of zero differences. Monte Carlo sign-flip checks use a plus-one correction and rely on the corresponding symmetry or exchangeability interpretation. They are sensitivity analyses, not independent experimental replications.

The paired outcomes in Table~\ref{tab:allpaired} show how often the gains occur. Against budgeted FullEA, DPFR-EA wins 49 of 64 distributed-drift pairs and 61 of 64 global-drift pairs. Against unbounded FullEA, the corresponding win counts are 11 and 28.

\begin{table}[!htbp]
\centering\footnotesize
\caption{Complete deterministic family: paired final success differences, 64 seeds per regime. CI is a 95\% percentile bootstrap interval. $p_g$ is Holm-adjusted across all 66 tests; $p_s$ is a Monte Carlo paired sign-flip check. W/T/L are wins/ties/losses. $d_z$ uses the standard deviation of paired differences and is undefined for constant zero differences.}
\label{tab:allpaired}
\setlength{\tabcolsep}{4pt}
\renewcommand{\arraystretch}{0.90}
\begin{adjustbox}{max width=\linewidth,max totalheight=0.86\textheight}
\begin{tabular}{@{}llrrrrrr@{}}
\toprule
Comparison & Regime & Difference [95\% CI] & $d_z$ & W/T/L & $p_g$ & $p_s$ & $n$\\
\midrule
DPFR vs Full (512) & local & -0.047 [-0.095, +0.002] & -0.24 & 23/5/36 & 1.000 & 0.064 & 64\\
DPFR vs Full (512) & distributed & +0.185 [+0.128, +0.240] & 0.80 & 49/1/14 & $<10^{-4}$ & $<10^{-4}$ & 64\\
DPFR vs Full (512) & global & +0.390 [+0.339, +0.438] & 1.88 & 61/0/3 & $<10^{-4}$ & $<10^{-4}$ & 64\\
DPFR vs Full (512) & recurring & +0.005 [-0.011, +0.021] & 0.07 & 6/52/6 & 1.000 & 0.565 & 64\\
DPFR vs Full (512) & cascading & +0.047 [-0.013, +0.106] & 0.19 & 34/2/28 & 1.000 & 0.128 & 64\\
DPFR vs Full (512) & sparse & -0.017 [-0.054, +0.022] & -0.11 & 20/16/28 & 1.000 & 0.400 & 64\\
DPFR vs Full (unbounded) & local & -0.013 [-0.038, +0.011] & -0.13 & 8/48/8 & 1.000 & 0.328 & 64\\
DPFR vs Full (unbounded) & distributed & +0.006 [-0.023, +0.035] & 0.05 & 11/44/9 & 1.000 & 0.699 & 64\\
DPFR vs Full (unbounded) & global & -0.004 [-0.057, +0.046] & -0.02 & 28/15/21 & 1.000 & 0.887 & 64\\
DPFR vs Full (unbounded) & recurring & -0.002 [-0.006, +0.000] & -0.12 & 0/63/1 & 1.000 & 1.000 & 64\\
DPFR vs Full (unbounded) & cascading & -0.004 [-0.028, +0.019] & -0.05 & 6/51/7 & 1.000 & 0.731 & 64\\
DPFR vs Full (unbounded) & sparse & +0.003 [-0.013, +0.021] & 0.04 & 4/55/5 & 1.000 & 0.760 & 64\\
Coverage vs Full (512) & local & +0.011 [-0.038, +0.062] & 0.06 & 26/7/31 & 1.000 & 0.651 & 64\\
Coverage vs Full (512) & distributed & +0.224 [+0.166, +0.284] & 0.93 & 54/1/9 & $<10^{-4}$ & $<10^{-4}$ & 64\\
Coverage vs Full (512) & global & +0.394 [+0.339, +0.447] & 1.79 & 60/1/3 & $<10^{-4}$ & $<10^{-4}$ & 64\\
Coverage vs Full (512) & recurring & +0.010 [-0.005, +0.025] & 0.16 & 6/54/4 & 1.000 & 0.208 & 64\\
Coverage vs Full (512) & cascading & +0.085 [+0.024, +0.147] & 0.34 & 36/7/21 & 0.417 & 0.008 & 64\\
Coverage vs Full (512) & sparse & -0.024 [-0.059, +0.011] & -0.17 & 20/21/23 & 1.000 & 0.202 & 64\\
Reuse hill vs Full hill (512) & local & -0.110 [-0.174, -0.045] & -0.41 & 18/2/44 & 0.054 & 0.002 & 64\\
Reuse hill vs Full hill (512) & distributed & +0.251 [+0.195, +0.307] & 1.10 & 55/1/8 & $<10^{-4}$ & $<10^{-4}$ & 64\\
Reuse hill vs Full hill (512) & global & +0.226 [+0.171, +0.283] & 0.98 & 55/2/7 & $<10^{-4}$ & $<10^{-4}$ & 64\\
Reuse hill vs Full hill (512) & recurring & -0.172 [-0.226, -0.119] & -0.79 & 15/1/48 & $<10^{-4}$ & $<10^{-4}$ & 64\\
Reuse hill vs Full hill (512) & cascading & +0.029 [-0.025, +0.081] & 0.13 & 36/1/27 & 1.000 & 0.303 & 64\\
Reuse hill vs Full hill (512) & sparse & -0.149 [-0.207, -0.089] & -0.62 & 16/5/43 & 0.001 & $<10^{-4}$ & 64\\
DPFR vs LRU (256) & local & +0.003 [-0.023, +0.030] & 0.03 & 13/41/10 & 1.000 & 0.810 & 64\\
DPFR vs LRU (256) & distributed & -0.023 [-0.065, +0.016] & -0.14 & 15/34/15 & 1.000 & 0.286 & 64\\
DPFR vs LRU (256) & global & +0.010 [-0.039, +0.058] & 0.05 & 24/15/25 & 1.000 & 0.715 & 64\\
DPFR vs LRU (256) & recurring & -0.002 [-0.010, +0.005] & -0.07 & 1/60/3 & 1.000 & 0.634 & 64\\
DPFR vs LRU (256) & cascading & -0.023 [-0.050, +0.002] & -0.21 & 10/39/15 & 1.000 & 0.092 & 64\\
DPFR vs LRU (256) & sparse & -0.016 [-0.046, +0.013] & -0.13 & 10/40/14 & 1.000 & 0.292 & 64\\
DPFR vs Oracle & local & -0.013 [-0.037, +0.010] & -0.13 & 8/48/8 & 1.000 & 0.321 & 64\\
DPFR vs Oracle & distributed & +0.006 [-0.021, +0.034] & 0.05 & 11/44/9 & 1.000 & 0.703 & 64\\
DPFR vs Oracle & global & -0.006 [-0.059, +0.043] & -0.03 & 29/15/20 & 1.000 & 0.820 & 64\\
DPFR vs Oracle & recurring & -0.002 [-0.006, +0.000] & -0.12 & 0/63/1 & 1.000 & 1.000 & 64\\
DPFR vs Oracle & cascading & -0.004 [-0.028, +0.019] & -0.05 & 6/51/7 & 1.000 & 0.734 & 64\\
DPFR vs Oracle & sparse & +0.003 [-0.013, +0.021] & 0.04 & 4/55/5 & 1.000 & 0.757 & 64\\
DPFR vs Candidate-only & local & -0.033 [-0.083, +0.018] & -0.16 & 22/7/35 & 1.000 & 0.198 & 64\\
DPFR vs Candidate-only & distributed & +0.138 [+0.074, +0.203] & 0.52 & 43/4/17 & 0.009 & $<0.001$ & 64\\
DPFR vs Candidate-only & global & +0.386 [+0.332, +0.438] & 1.77 & 60/0/4 & $<10^{-4}$ & $<10^{-4}$ & 64\\
DPFR vs Candidate-only & recurring & +0.004 [-0.008, +0.017] & 0.08 & 5/56/3 & 1.000 & 0.509 & 64\\
DPFR vs Candidate-only & cascading & +0.010 [-0.044, +0.064] & 0.04 & 33/3/28 & 1.000 & 0.721 & 64\\
DPFR vs Candidate-only & sparse & -0.026 [-0.063, +0.010] & -0.17 & 16/18/30 & 1.000 & 0.170 & 64\\
DPFR vs FlushEA & local & -0.019 [-0.037, -0.003] & -0.27 & 3/52/9 & 0.914 & 0.029 & 64\\
DPFR vs FlushEA & distributed & -0.022 [-0.053, +0.004] & -0.19 & 7/50/7 & 1.000 & 0.145 & 64\\
DPFR vs FlushEA & global & +0.000 [+0.000, +0.000] & -- & 0/64/0 & 1.000 & 1.000 & 64\\
DPFR vs FlushEA & recurring & -0.004 [-0.014, +0.005] & -0.12 & 1/60/3 & 1.000 & 0.618 & 64\\
DPFR vs FlushEA & cascading & -0.010 [-0.041, +0.018] & -0.09 & 6/49/9 & 1.000 & 0.480 & 64\\
DPFR vs FlushEA & sparse & +0.004 [-0.009, +0.018] & 0.07 & 5/55/4 & 1.000 & 0.625 & 64\\
FlushEA vs Full (512) & local & -0.028 [-0.077, +0.024] & -0.13 & 22/5/37 & 1.000 & 0.305 & 64\\
FlushEA vs Full (512) & distributed & +0.207 [+0.152, +0.262] & 0.91 & 52/0/12 & $<10^{-4}$ & $<10^{-4}$ & 64\\
FlushEA vs Full (512) & global & +0.390 [+0.339, +0.440] & 1.88 & 61/0/3 & $<10^{-4}$ & $<10^{-4}$ & 64\\
FlushEA vs Full (512) & recurring & +0.009 [-0.005, +0.025] & 0.15 & 6/54/4 & 1.000 & 0.215 & 64\\
FlushEA vs Full (512) & cascading & +0.057 [-0.001, +0.113] & 0.24 & 38/1/25 & 1.000 & 0.063 & 64\\
FlushEA vs Full (512) & sparse & -0.021 [-0.058, +0.017] & -0.13 & 20/17/27 & 1.000 & 0.293 & 64\\
DPFR vs Task-only & local & +0.462 [+0.421, +0.504] & 2.70 & 64/0/0 & $<10^{-4}$ & $<10^{-4}$ & 64\\
DPFR vs Task-only & distributed & +0.581 [+0.543, +0.618] & 3.79 & 64/0/0 & $<10^{-4}$ & $<10^{-4}$ & 64\\
DPFR vs Task-only & global & +0.529 [+0.488, +0.569] & 3.14 & 64/0/0 & $<10^{-4}$ & $<10^{-4}$ & 64\\
DPFR vs Task-only & recurring & +0.240 [+0.202, +0.279] & 1.53 & 52/12/0 & $<10^{-4}$ & $<10^{-4}$ & 64\\
DPFR vs Task-only & cascading & +0.556 [+0.507, +0.604] & 2.74 & 64/0/0 & $<10^{-4}$ & $<10^{-4}$ & 64\\
DPFR vs Task-only & sparse & +0.373 [+0.330, +0.416] & 2.11 & 60/3/1 & $<10^{-4}$ & $<10^{-4}$ & 64\\
DPFR vs Stale key & local & +0.210 [+0.155, +0.265] & 0.92 & 50/3/11 & $<10^{-4}$ & $<10^{-4}$ & 64\\
DPFR vs Stale key & distributed & +0.351 [+0.292, +0.409] & 1.44 & 57/0/7 & $<10^{-4}$ & $<10^{-4}$ & 64\\
DPFR vs Stale key & global & +0.406 [+0.345, +0.464] & 1.64 & 59/0/5 & $<10^{-4}$ & $<10^{-4}$ & 64\\
DPFR vs Stale key & recurring & +0.127 [+0.096, +0.159] & 0.99 & 36/28/0 & $<10^{-4}$ & $<10^{-4}$ & 64\\
DPFR vs Stale key & cascading & +0.258 [+0.195, +0.320] & 1.01 & 53/0/11 & $<10^{-4}$ & $<10^{-4}$ & 64\\
DPFR vs Stale key & sparse & +0.123 [+0.081, +0.166] & 0.71 & 37/12/15 & $<0.001$ & $<10^{-4}$ & 64\\
\bottomrule
\end{tabular}
\end{adjustbox}
\end{table}

\normalsize

In global drift, Table~\ref{tab:costs} shows DPFR-EA processing an average of 911 proposals per epoch compared with 51 for budgeted FullEA. Their tool-call counts are much closer, at 571 and 575. A fresh case may execute several tools, so the case and tool counters measure different work.

\begin{table}[!htbp]\centering\footnotesize
\caption{Resource use per epoch by regime (mean over 64 seeds and six epochs). Fresh evaluations and tool calls are search executions; hits are cache hits in search; validation fresh counts the validation evaluations of the epoch.}\label{tab:costs}
\begin{adjustbox}{max width=\linewidth}
\begin{tabular}{llrrrrr}\toprule
Method & Regime & Fresh & Hits & Proposals & Validation fresh & Tool calls\\\midrule
Full EA (512) & Local & 512 & 0 & 54 & 48 & 832\\
Full EA (512) & Distributed & 512 & 0 & 52 & 55 & 752\\
Full EA (512) & Global & 512 & 0 & 51 & 54 & 575\\
Full EA (512) & Recurring & 512 & 0 & 55 & 40 & 836\\
Full EA (512) & Cascading & 512 & 0 & 53 & 51 & 808\\
Full EA (512) & Sparse & 512 & 0 & 55 & 37 & 836\\
\midrule
DPFR-EA (512) & Local & 258 & 7953 & 1015 & 12 & 400\\
DPFR-EA (512) & Distributed & 301 & 7805 & 998 & 20 & 463\\
DPFR-EA (512) & Global & 410 & 7069 & 911 & 28 & 571\\
DPFR-EA (512) & Recurring & 246 & 7936 & 1013 & 9 & 381\\
DPFR-EA (512) & Cascading & 269 & 7960 & 1017 & 15 & 424\\
DPFR-EA (512) & Sparse & 247 & 7953 & 1016 & 8 & 390\\
\midrule
FlushEA (512) & Local & 284 & 7885 & 1010 & 21 & 438\\
FlushEA (512) & Distributed & 315 & 7781 & 997 & 25 & 482\\
FlushEA (512) & Global & 410 & 7069 & 911 & 28 & 571\\
FlushEA (512) & Recurring & 284 & 7845 & 1006 & 19 & 442\\
FlushEA (512) & Cascading & 294 & 7908 & 1013 & 22 & 461\\
FlushEA (512) & Sparse & 269 & 7915 & 1013 & 13 & 422\\
\midrule
Full EA (unbounded) & Local & 8280 & 0 & 1024 & 48 & 13791\\
Full EA (unbounded) & Distributed & 8312 & 0 & 1024 & 57 & 13811\\
Full EA (unbounded) & Global & 8385 & 0 & 1024 & 60 & 13330\\
Full EA (unbounded) & Recurring & 8272 & 0 & 1024 & 41 & 13680\\
Full EA (unbounded) & Cascading & 8288 & 0 & 1024 & 52 & 13779\\
Full EA (unbounded) & Sparse & 8269 & 0 & 1024 & 36 & 13724\\
\midrule
\bottomrule\end{tabular}
\end{adjustbox}\end{table}

\begin{table}[!htbp]\centering\footnotesize\setlength{\tabcolsep}{3pt}
\caption{Sensitivity of interval-inclusion decisions to the margin, and minimum detectable paired difference (MDE, 80\% power, $n=64$). E means the 90\% bootstrap interval lies inside $\pm m$ for margin $m$; the last column is the bootstrap-seed check (seeds 17, 1, 2) at margin $0.05$.}\label{tab:sensitivity}
\begin{adjustbox}{max width=\linewidth}
\begin{tabular}{llcccccc}\toprule
Comparison & Regime & Diff & MDE & E at 0.02 & E at 0.05 & E at 0.10 & Seeds agree\\\midrule
DPFR-EA vs Full EA (unbounded) & Local & -0.013 & 0.035 & -- & E & E & yes\\
DPFR-EA vs Full EA (unbounded) & Distributed & +0.006 & 0.041 & -- & E & E & yes\\
DPFR-EA vs Full EA (unbounded) & Global & -0.004 & 0.074 & -- & E & E & yes\\
DPFR-EA vs Full EA (unbounded) & Recurring & -0.002 & 0.006 & E & E & E & yes\\
DPFR-EA vs Full EA (unbounded) & Cascading & -0.004 & 0.033 & -- & E & E & yes\\
DPFR-EA vs Full EA (unbounded) & Sparse & +0.003 & 0.025 & E & E & E & yes\\
\midrule
DPFR-EA vs FlushEA & Local & -0.019 & 0.025 & -- & E & E & yes\\
DPFR-EA vs FlushEA & Distributed & -0.022 & 0.042 & -- & E & E & yes\\
DPFR-EA vs FlushEA & Global & +0.000 & 0.000 & E & E & E & yes\\
DPFR-EA vs FlushEA & Recurring & -0.004 & 0.013 & E & E & E & yes\\
DPFR-EA vs FlushEA & Cascading & -0.010 & 0.039 & -- & E & E & yes\\
DPFR-EA vs FlushEA & Sparse & +0.004 & 0.020 & E & E & E & yes\\
\midrule
DPFR-EA vs Full EA (512) & Local & -0.047 & 0.068 & -- & -- & E & yes\\
DPFR-EA vs Full EA (512) & Distributed & +0.185 & 0.081 & -- & -- & -- & yes\\
DPFR-EA vs Full EA (512) & Global & +0.390 & 0.072 & -- & -- & -- & yes\\
DPFR-EA vs Full EA (512) & Recurring & +0.005 & 0.024 & E & E & E & yes\\
DPFR-EA vs Full EA (512) & Cascading & +0.047 & 0.086 & -- & -- & E & yes\\
DPFR-EA vs Full EA (512) & Sparse & -0.017 & 0.055 & -- & E & E & yes\\
\midrule
\bottomrule\end{tabular}
\end{adjustbox}\end{table}

Against unbounded FullEA, all six regimes in Table~\ref{tab:sensitivity} meet the $0.05$ and $0.10$ margins. Only recurring and sparse drift meet $0.02$.

The exploratory interval criterion requires a 90\% bootstrap interval to lie entirely inside $[-m,m]$, for margins $m=0.02$, $0.05$, and $0.10$. It is not a TOST $p$-value and does not establish that every possible effect is zero. Bootstrap-seed sensitivity uses seeds 17, 1, and 2. The approximate detectable difference $2.80s_d/\sqrt{64}$ does not account for multiplicity or the complications introduced by discrete scores. The selected-genome path check is limited to epoch boundaries. All 246 runs that reach the proposal cap in every epoch agree with nonbinding full evaluation; all 123 differing runs are fresh-budget-bound in at least one epoch.

\subsubsection{Physical Model Quality and Cost}

\begin{figure}[!htbp]
\centering
\includegraphics[width=.94\linewidth]{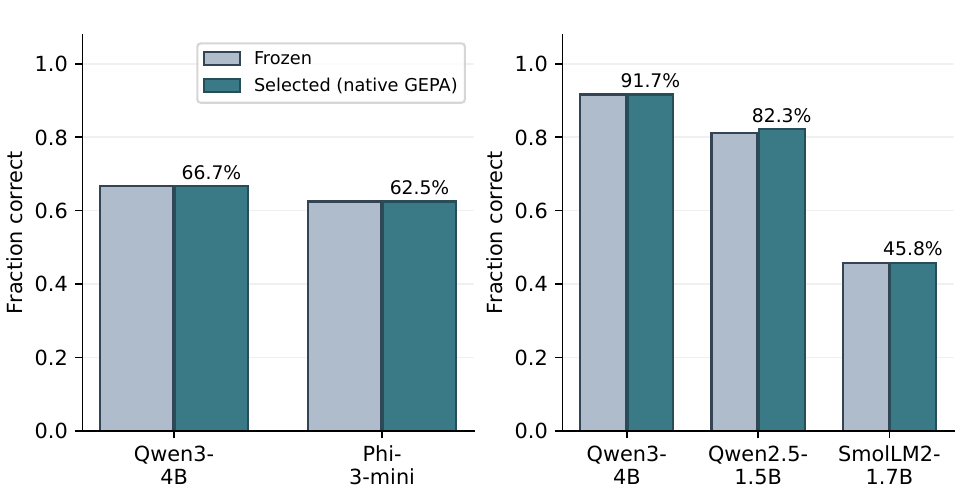}
\caption{Fresh held-out accuracy for frozen and GEPA-selected instructions. The 24-item pilot (left) and shared 48-item follow-up (right) use different test splits and token allowances. Both instructions in each pair are tested on the same items. Selected bars show mean accuracy across the available native GEPA search seeds (Table~\ref{tab:modelquality}).}
\label{fig:modelquality}
\end{figure}

Table~\ref{tab:modelquality} gives the seed-level results behind Fig.~\ref{fig:modelquality}. The selected Qwen2.5 mean in the shared-split panel is 82.3\%, a gain of half a correct answer on average across its two seeds.
\begin{table}[!htbp]\centering\footnotesize
\caption{Fresh held-out quality. P is the initial pilot (eight identities per domain); F is the Qwen3 follow-up and E the added-model replication (16 per domain). S/T/A are correct counts for sentiment, topic, and arithmetic. Only F and E share examples and output caps. The selected column uses native GEPA; changed refers to the instruction, not its score. $\Delta$ is selected minus frozen accuracy in percentage points.}\label{tab:modelquality}
\begin{adjustbox}{max width=\linewidth}
\begin{tabular}{llrllrrc}\toprule
Model & Data & Seed & Frozen S/T/A & Selected S/T/A & Correct & $\Delta$ pp & Changed\\\midrule
Qwen3-4B & P & 0 & 8/6/2 & 8/6/2 & 16/24 & +0.00 & no\\
Qwen3-4B & P & 1 & 8/6/2 & 8/6/2 & 16/24 & +0.00 & no\\
Phi-3-mini & P & 0 & 8/6/1 & 8/6/1 & 15/24 & +0.00 & no\\
Phi-3-mini & P & 1 & 8/6/1 & 8/6/1 & 15/24 & +0.00 & no\\
Qwen3-4B & F & 0 & 16/13/15 & 16/13/15 & 44/48 & +0.00 & no\\
Qwen2.5-1.5B & E & 0 & 14/13/12 & 14/13/12 & 39/48 & +0.00 & no\\
Qwen2.5-1.5B & E & 1 & 14/13/12 & 15/13/12 & 40/48 & +2.08 & yes\\
SmolLM2-1.7B & E & 0 & 13/6/3 & 13/6/3 & 22/48 & +0.00 & yes\\
SmolLM2-1.7B & E & 1 & 13/6/3 & 13/6/3 & 22/48 & +0.00 & no\\
\bottomrule\end{tabular}
\end{adjustbox}\end{table}

The added models show different revision behaviour. Qwen2.5-1.5B starts at 39/48 and reaches 40/48 at search seed 1, correcting two previously wrong answers and breaking one previously correct answer. Seed 0 remains at 39/48. The positive seed retains a labelled training example in its sentiment instruction despite the request to avoid copied feedback. Its net gain of one test case therefore cannot be attributed solely to a general instruction change.

SmolLM2-1.7B remains at 22/48 at both search seeds. At seed 0 its changed instruction corrects five answers and breaks five others. The news revision describes a single-label task as having multiple correct answers and retains a long feedback-style explanation despite the brevity instruction. That failure is observed in the output; its cause is not isolated experimentally.

The best validation scores are 10/12 for the positive Qwen2.5 run and 9/12 for the changed SmolLM2 run. These small validation sets do not support a broad quality conclusion. The added-model audit reports matching complete-evidence and reflection streams in all eight coupled cache comparisons, which tests cache consistency rather than independent replication of a quality gain.

Across two search seeds, task reuse reduces optimisation generations from 108 to 73 for Qwen3-4B (P), from 108 to 73 for Phi-3-mini (P), from 215 to 112 for Qwen2.5-1.5B (E), and from 198 to 107 for SmolLM2-1.7B (E). The respective generation reductions are 32.4\%, 32.4\%, 47.9\% and 46.0\%; processed-token reductions are 26.4\%, 26.7\%, 41.3\% and 34.4\%. These counts include actor and reflection inference and exclude fresh final testing.

\begin{figure}[!htbp]
\centering
\includegraphics[width=.94\linewidth]{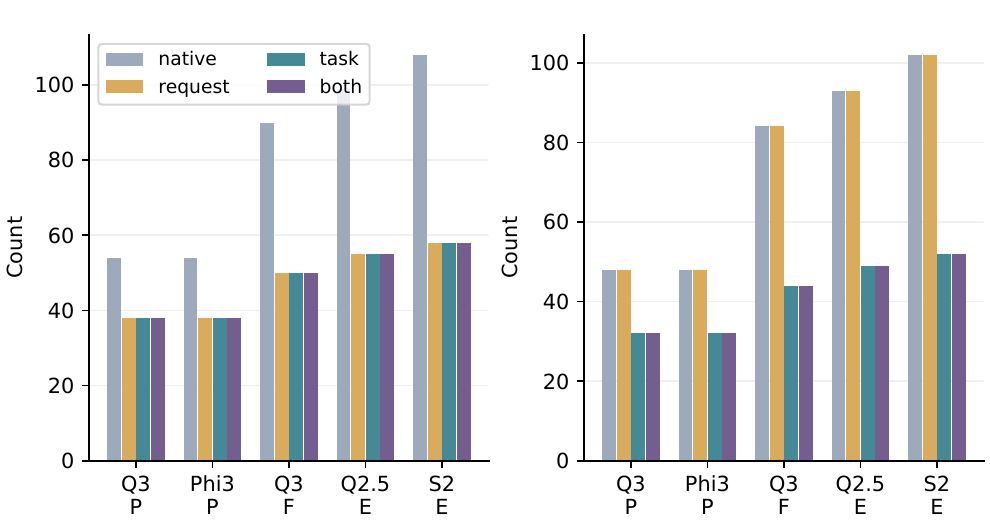}
\caption{Optimization work at seed~0 by cache configuration. The left panel counts actor and reflection generations together. The right panel counts scorer executions. All arms retain native GEPA caching. Fresh final tests are counted separately. Q3, Phi3, Q2.5, and S2 denote Qwen3-4B, Phi-3-mini, Qwen2.5-1.5B, and SmolLM2-1.7B, respectively. P, F, and E identify the protocols in Table~\ref{tab:modelquality}.}
\label{fig:modelcost}
\end{figure}

\begin{revision}
Figure~\ref{fig:modelcost} reports optimization work at seed~0. Within each model and protocol, the three added-cache arms use the same number of actor and reflection generations. The task and combined arms also avoid scoring on whole-record hits. Table~\ref{tab:modelcells} reports the corresponding counts for every completed cell.
\end{revision}

In the initial pilot, the short token caps cause 159 actor generations and 102 selected-prompt test generations to end at their length limits; no reflection generations are truncated. Native GEPA achieves 16/24 for Qwen3 and 15/24 for Phi, matching the respective frozen instructions. At seed 0, request, task, and combined caching each require 38 optimization generations for either model. The equality of these generation counts is consistent with exact-request caching already avoiding repeated actor calls in this protocol; it does not show that the task cache independently reduces actor generations.

The Qwen3 follow-up obtains 44/48 for both the frozen and selected instruction. All six revisions tie their parent on the sampled training batch and are rejected before wider validation. The higher frozen score therefore cannot identify an effect of longer answers: the data split and reflection batches also differ from the initial pilot.

These physical experiments use a fixed logical search policy. Saved calls are not reinvested in additional GEPA proposals. A changed prompt or a positive point difference in a small added-model run would require replication before supporting a general quality claim. Native caching, short searches, small validation sets, self-reflection, quantized models, and possible pretraining exposure all constrain the interpretation.

\subsubsection{Recorded Evidence Audit}

The retained generation logs record the complete request, output, role, token use, finish reason, elapsed time, and associated hashes. Request-cache hits link to the generation from which the response was reused. Task logs record task and candidate identities, the projected key, score, and complete-evidence hash. For each uncached case, the audit reconstructs the guidance from the recorded request, rebuilds the projected key, and independently recomputes the complete feedback record from the model output and task reference. Each task hit must resolve to an earlier complete record in the same experimental cell. The audit also reconciles physical calls and tokens, checks scorer and fresh-test accounting, and compares ordered evaluation and reflection streams across cache arms.

\begin{table}[!htbp]\centering\footnotesize
\caption{Physical record audit. The cells column gives the number of completed runs. Evidence, reflection, and tests give matching paired comparisons over comparisons audited. Variation is the number of repeated request keys with multiple output hashes over all repeated keys. Identity is checked within each model/protocol only.}\label{tab:modelaudit}
\begin{adjustbox}{max width=\linewidth}
\begin{tabular}{llrrrrr}\toprule
Model & Data & Cells & Evidence & Reflection & Tests & Variation\\\midrule
Qwen3 & P & 6 & 4/4 & 4/4 & 4/4 & 0/74\\
Phi-3 & P & 6 & 4/4 & 4/4 & 4/4 & 0/74\\
Qwen3 & F & 4 & 3/3 & 3/3 & 3/3 & 0/98\\
Qwen2.5 & E & 6 & 4/4 & 4/4 & 4/4 & 0/152\\
SmolLM2 & E & 6 & 4/4 & 4/4 & 4/4 & 0/146\\
\bottomrule\end{tabular}
\end{adjustbox}\end{table}

Table~\ref{tab:modelaudit} records agreement of complete evidence, reflection, and fresh tests across all 19 coupled comparisons. Qwen2.5 has the largest set of repeated request keys. Each of its 152 keys yields a single output hash. This is finite same-machine evidence, not a guarantee of output identity on another backend, machine, or remotely served model. The added-model runs use four threads per process on a machine with an eight-CPU quota and an 8-GiB memory limit. The original studies use the same quota and memory class. Concurrent processes make recorded elapsed times descriptive rather than controlled latency comparisons. Section~\ref{sec:modelcosts} reports every completed cell, token split, truncation count, and scoring time.

\subsubsection{Cache-Boundary Comparison on Archived GEPA Streams}\label{sec:boundaryreplay}

\begin{latestrevision}
We replayed nine native-arm streams in request order after GEPA's native caching, excluding reflection and held-out calls. The full-candidate cache uses task identity and the complete candidate fingerprint. DPFR uses the logged projected key before rendering. The exact-request cache stores the model output, and the post-render cache uses the task and exact request to retrieve the whole record. A fifth arm combines exact-request caching with a separate deterministic scorer cache. Its scorer key includes the mode, reference, raw output and scorer identity. It assembles the returned record with the current question and guidance. We held the execution and scorer identities fixed within each stream, started each cache empty, and verified the staged outputs and complete records against the archived digests. The analysis replays recorded calls and does not execute new inference.

\begin{table}[!htbp]
\centering\footnotesize\latestrevisioncolor
\caption{Cache hits across nine archived native GEPA search streams with nonbinding retention. The exact-request and post-render record caches hit at the same positions as DPFR. The scorer column counts feedback hits in the separate scorer cache. P, F and E identify protocols in Table~\ref{tab:modelquality}.}
\label{tab:boundaryreplay}
\begin{adjustbox}{max width=\linewidth}
\begin{tabular}{@{}llrrrrr@{}}
\toprule
Model & Protocol & Requests & Full-candidate hits & DPFR hits & Scorer hits & Added record hits\\
\midrule
Qwen3-4B & P & 96 & 12 & 35 & 56 & 23 \\
Phi-3-mini & P & 96 & 12 & 35 & 46 & 23 \\
Qwen3-4B & F & 84 & 16 & 40 & 57 & 24 \\
Qwen2.5-1.5B & E & 203 & 36 & 103 & 136 & 67 \\
SmolLM2-1.7B & E & 186 & 32 & 91 & 127 & 59 \\
\midrule
\textbf{Total} &  & 665 & 108 & 304 & 422 & 196 \\
\bottomrule
\end{tabular}
\end{adjustbox}
\end{table}

Table~\ref{tab:boundaryreplay} shows 196 additional whole-record hits for projected keys over full-candidate keys. Exact-request caching and the post-render record cache hit at the same positions as DPFR. With nonbinding retention, each avoids 304 actor calls, and both whole-record caches also avoid 304 scorer calls. The separate scorer cache avoids 422 scorer calls, including 118 on first occurrences of actor requests. It reuses only the feedback produced by the scorer. The same actor output can support that feedback even when the current guidance differs.

\begin{table}[!htbp]
\centering\footnotesize\latestrevisioncolor
\caption{Capacity sensitivity on 665 archived actor requests. Caches use least-recently-used eviction. Valid arms report actor/scorer calls. Native GEPA alone requires $665/665$ calls. The last column gives wrong/total hits for the output-key whole-record control. The entry limit $J$ applies to each cache, with separate request and scorer stores in the combined arm.}
\label{tab:stagedreplay}
\begin{adjustbox}{max width=\linewidth}
\begin{tabular}{@{}rrrrrr@{}}
\toprule
$J$ & Full candidate & Exact request & Post-render or DPFR & Request + scorer & Output-key wrong/total\\
\midrule
4 & 665/665 & 607/665 & 607/607 & 607/557 & 10/68 \\
16 & 598/598 & 418/665 & 418/418 & 418/288 & 32/284 \\
32 & 569/569 & 367/665 & 367/367 & 367/244 & 34/334 \\
64 & 557/557 & 361/665 & 361/361 & 361/243 & 35/339 \\
\bottomrule
\end{tabular}
\end{adjustbox}
\end{table}

The four request-based and projected arms have equal actor counts at every tested capacity in Table~\ref{tab:stagedreplay}. The request-plus-scorer arm uses two stores, with the listed capacity applied to each. As a failure control, a whole-record cache keyed by task and actor output returns the wrong record on 35 of 339 hits at nonbinding capacity. The output and scored feedback agree in all 35 cases, but the restored record contains the earlier candidate's guidance. Rebuilding the record from the current inputs avoids that error.

The counters distinguish costs that occur at different stages. With nonbinding retention on these streams, the two-stage arm and DPFR require the same actor calls. DPFR skips rendering and record assembly on 304 hits, and the two-stage arm saves 118 additional scorer calls. If $c_r$, $c_a$ and $c_v$ are constant rendering, assembly and scorer costs and $C_{\rm stage}$ and $C_{\rm DPFR}$ include all other service overhead, the time difference in this accounting model is
\[
T_{\rm stage}-T_{\rm DPFR}
 = 304(c_r+c_a)-118c_v + C_{\rm stage}-C_{\rm DPFR}.
\]
The model assumes matched actor work and a common logical stream. Which arm is faster depends on the measured stage costs, lookup and copying overhead, and the memory needed by each store.
\end{latestrevision}

\subsubsection{Per-Run Model Costs and Generation Accounting}
\label{sec:modelcosts}

Table~\ref{tab:modelcells} links the saved calls to the type of hit. For Qwen2.5 at seed 0, each single-cache arm avoids 44 actor calls, and the whole-task hits also avoid 44 scorer calls.

\begin{table}[!htbp]
\centering\footnotesize
\caption{All completed physical LLM cells. P/F/E identify protocols, not independent domains. A/R counts actor/reflection generations, T hits are whole-task hits, R hits are exact-request hits. Logical cases are adapter requests after GEPA native caching; tokens count actor and reflection only. Tests are reported in the ledger.}
\label{tab:modelcells}
\setlength{\tabcolsep}{4pt}
\renewcommand{\arraystretch}{0.90}
\begin{adjustbox}{max width=\linewidth,max totalheight=0.86\textheight}
\begin{tabular}{@{}lllrrrrrrr@{}}
\toprule
Model & Data & Arm & Seed & Logical & A/R & T hits & R hits & Scorers & Tokens\\
\midrule
Qwen3 & P & native & 0 & 48 & 48/6 & 0 & 0 & 48 & 9,591\\
Qwen3 & P & task & 0 & 48 & 32/6 & 16 & 0 & 32 & 7,343\\
Qwen3 & P & request & 0 & 48 & 32/6 & 0 & 16 & 48 & 7,343\\
Qwen3 & P & both & 0 & 48 & 32/6 & 16 & 0 & 32 & 7,343\\
Qwen3 & P & native & 1 & 48 & 48/6 & 0 & 0 & 48 & 9,642\\
Qwen3 & P & task & 1 & 48 & 29/6 & 19 & 0 & 29 & 6,822\\
Phi-3 & P & native & 0 & 48 & 48/6 & 0 & 0 & 48 & 10,412\\
Phi-3 & P & task & 0 & 48 & 32/6 & 16 & 0 & 32 & 7,969\\
Phi-3 & P & request & 0 & 48 & 32/6 & 0 & 16 & 48 & 7,969\\
Phi-3 & P & both & 0 & 48 & 32/6 & 16 & 0 & 32 & 7,969\\
Phi-3 & P & native & 1 & 48 & 48/6 & 0 & 0 & 48 & 10,273\\
Phi-3 & P & task & 1 & 48 & 29/6 & 19 & 0 & 29 & 7,191\\
Qwen3 & F & native & 0 & 84 & 84/6 & 0 & 0 & 84 & 19,521\\
Qwen3 & F & task & 0 & 84 & 44/6 & 40 & 0 & 44 & 12,120\\
Qwen3 & F & request & 0 & 84 & 44/6 & 0 & 40 & 84 & 12,120\\
Qwen3 & F & both & 0 & 84 & 44/6 & 40 & 0 & 44 & 12,120\\
Qwen2.5 & E & native & 0 & 93 & 93/6 & 0 & 0 & 93 & 25,523\\
Qwen2.5 & E & task & 0 & 93 & 49/6 & 44 & 0 & 49 & 15,959\\
Qwen2.5 & E & request & 0 & 93 & 49/6 & 0 & 44 & 93 & 15,959\\
Qwen2.5 & E & both & 0 & 93 & 49/6 & 44 & 0 & 49 & 15,959\\
Qwen2.5 & E & native & 1 & 110 & 110/6 & 0 & 0 & 110 & 32,414\\
Qwen2.5 & E & task & 1 & 110 & 51/6 & 59 & 0 & 51 & 18,066\\
SmolLM2 & E & native & 0 & 102 & 102/6 & 0 & 0 & 102 & 28,500\\
SmolLM2 & E & task & 0 & 102 & 52/6 & 50 & 0 & 52 & 18,057\\
SmolLM2 & E & request & 0 & 102 & 52/6 & 0 & 50 & 102 & 18,057\\
SmolLM2 & E & both & 0 & 102 & 52/6 & 50 & 0 & 52 & 18,057\\
SmolLM2 & E & native & 1 & 84 & 84/6 & 0 & 0 & 84 & 20,338\\
SmolLM2 & E & task & 1 & 84 & 43/6 & 41 & 0 & 43 & 13,969\\
\bottomrule
\end{tabular}
\end{adjustbox}
\end{table}

The token split in Table~\ref{tab:modeldetails} locates the saving in actor inference. For the Qwen3 follow-up, native-to-task actor tokens fall from 15\,636 to 8\,235 while reflection uses 3\,885 tokens in both arms.

\begin{table}[!htbp]
\centering\footnotesize
\caption{Per-cell token and timing detail. A and R are actor and reflection tokens. Scorer is milliseconds for label/numeric matching. Elapsed is optimisation seconds under concurrent CPU workloads. Length A/R/T counts capped actor/reflection/selected-test generations. These elapsed times are not controlled speedups.}
\label{tab:modeldetails}
\setlength{\tabcolsep}{4pt}
\renewcommand{\arraystretch}{0.90}
\begin{adjustbox}{max width=\linewidth,max totalheight=0.86\textheight}
\begin{tabular}{@{}lllrrrrrr@{}}
\toprule
Model & Data & Arm & Seed & A tokens & R tokens & Scorer ms & Elapsed s & Length A/R/T\\
\midrule
Qwen3 & P & native & 0 & 7,087 & 2,504 & 0.918 & 361.9 & 8/0/7\\
Qwen3 & P & task & 0 & 4,839 & 2,504 & 0.595 & 287.8 & 7/0/7\\
Qwen3 & P & request & 0 & 4,839 & 2,504 & 0.723 & 240.9 & 7/0/7\\
Qwen3 & P & both & 0 & 4,839 & 2,504 & 0.587 & 251.1 & 7/0/7\\
Qwen3 & P & native & 1 & 7,112 & 2,530 & 0.948 & 325.5 & 8/0/7\\
Qwen3 & P & task & 1 & 4,292 & 2,530 & 0.638 & 212.7 & 5/0/7\\
Phi-3 & P & native & 0 & 7,463 & 2,949 & 1.129 & 425.7 & 26/0/10\\
Phi-3 & P & task & 0 & 5,020 & 2,949 & 0.636 & 278.9 & 18/0/10\\
Phi-3 & P & request & 0 & 5,020 & 2,949 & 0.826 & 266.2 & 18/0/10\\
Phi-3 & P & both & 0 & 5,020 & 2,949 & 0.858 & 273.0 & 18/0/10\\
Phi-3 & P & native & 1 & 7,587 & 2,686 & 0.977 & 317.5 & 24/0/10\\
Phi-3 & P & task & 1 & 4,505 & 2,686 & 0.618 & 206.1 & 13/0/10\\
Qwen3 & F & native & 0 & 15,636 & 3,885 & 1.976 & 782.1 & 0/0/0\\
Qwen3 & F & task & 0 & 8,235 & 3,885 & 0.958 & 458.5 & 0/0/0\\
Qwen3 & F & request & 0 & 8,235 & 3,885 & 1.755 & 487.3 & 0/0/0\\
Qwen3 & F & both & 0 & 8,235 & 3,885 & 1.035 & 492.8 & 0/0/0\\
Qwen2.5 & E & native & 0 & 20,796 & 4,727 & 2.301 & 480.2 & 1/0/0\\
Qwen2.5 & E & task & 0 & 11,232 & 4,727 & 1.459 & 278.2 & 1/0/0\\
Qwen2.5 & E & request & 0 & 11,232 & 4,727 & 2.975 & 265.3 & 1/0/0\\
Qwen2.5 & E & both & 0 & 11,232 & 4,727 & 1.208 & 264.7 & 1/0/0\\
Qwen2.5 & E & native & 1 & 27,214 & 5,200 & 2.964 & 599.0 & 3/0/0\\
Qwen2.5 & E & task & 1 & 12,866 & 5,200 & 1.484 & 315.6 & 2/0/0\\
SmolLM2 & E & native & 0 & 23,081 & 5,419 & 2.099 & 507.3 & 1/1/0\\
SmolLM2 & E & task & 0 & 12,638 & 5,419 & 1.225 & 340.4 & 1/1/0\\
SmolLM2 & E & request & 0 & 12,638 & 5,419 & 1.643 & 350.2 & 1/1/0\\
SmolLM2 & E & both & 0 & 12,638 & 5,419 & 1.215 & 342.3 & 1/1/0\\
SmolLM2 & E & native & 1 & 15,635 & 4,703 & 1.893 & 424.7 & 0/2/0\\
SmolLM2 & E & task & 1 & 9,266 & 4,703 & 0.918 & 280.1 & 0/2/0\\
\bottomrule
\end{tabular}
\end{adjustbox}
\end{table}

Table~\ref{tab:modelledger} adds the fresh test account to these search totals. The Qwen3 follow-up contributes 240 optimization generations and 240 held-out generations across 48 test identities.

\begin{table}[!htbp]\centering\footnotesize
\caption{Physical generation ledger. Frozen and selected tests bypass both caches. Test IDs counts distinct held-out identities per model/protocol; repeated tests do not create additional identities. The historical 986-generation ToolSandbox archive is separate.}\label{tab:modelledger}
\begin{adjustbox}{max width=\linewidth}
\begin{tabular}{llrrrrrr}\toprule
Model & Data & Actor & Reflection & Frozen test & Selected tests & Total & Test IDs\\\midrule
Qwen3-4B & P & 221 & 36 & 24 & 144 & 425 & 24\\
Phi-3-mini & P & 221 & 36 & 24 & 144 & 425 & 24\\
Qwen3-4B & F & 216 & 24 & 48 & 192 & 480 & 48\\
Qwen2.5-1.5B & E & 401 & 36 & 48 & 288 & 773 & 48\\
SmolLM2-1.7B & E & 385 & 36 & 48 & 288 & 757 & 48\\
\bottomrule\end{tabular}
\end{adjustbox}\end{table}

Token counts include the processed prompt and completion tokens. Cached requests do not add physical tokens. Test calls always execute afresh, including repeated evaluations of an unchanged instruction; repeated calls do not create additional task identities. Scoring time covers deterministic label and numeric matching only. Process elapsed time covers the named optimization phase, but remains affected by concurrent CPU work.

\subsection{Mechanistic and Failure Analysis}
\label{sec:mechanistic}

\subsubsection{Restricted Renderer Coverage}
Five accepted template families test flat substitution, branches, loops, defaults, and arithmetic. The finite context pools contain 60 contexts and 1020 single-field perturbations, including perturbations to fields outside the predicted dependency roots. Each family also receives 1000 random requests drawn from its pool. Table~\ref{tab:certificate} reports zero wrong hits for projected and full-context keys on these checks and records the failures produced by deliberately truncated keys. The truncated loop key, for example, returns 664 wrong records over its 1000 requests. Four unsupported constructions---an external call, an include, a random filter, and attribute access---are rejected by the checker.

The deterministic filter whitelist comprises \texttt{default}, \texttt{join}, \texttt{length}, \texttt{lower}, \texttt{upper}, \texttt{trim}, \texttt{replace}, \texttt{int}, \texttt{float}, and \texttt{string}. Strict undefined-value handling, empty globals, the absence of a loader, and pinned configuration complete the restricted boundary. These finite checks support the implementation on the tested syntax and contexts. They do not verify arbitrary templates or establish the completeness of downstream tool dependencies. Exceptions are not stored as reusable fitness records by the physical-model adapter.

\begin{table}[!htbp]\centering\footnotesize
\caption{Restricted renderer checks. All projected and full-context keys return zero wrong hits over 1000 requests per template. The last column counts wrong hits for a deliberately truncated key. The perturbations test every context field; the pools are finite.}\label{tab:certificate}
\begin{adjustbox}{max width=\linewidth}
\begin{tabular}{lrrrr}\toprule
Template & Roots & Contexts & Checks & Wrong (trunc.)\\\midrule
flat & 2 & 8 & 136 & 495\\
branch & 3 & 16 & 272 & 252\\
loop & 2 & 12 & 204 & 664\\
default & 2 & 8 & 136 & 481\\
arithmetic & 3 & 16 & 272 & 521\\
\bottomrule\end{tabular}
\end{adjustbox}\end{table}

\subsubsection{Resource Changes and Retention}

The resource-change workload uses 24 pure rendered-record tasks and six guidance strings. Each record declares one task-specific resource and two shared identities, corresponding to the model and scorer. These identities belong to a deterministic record function; the workload does not make physical model calls. Four policies receive the same 1000 requests for each of 20 seeds. Every tenth request changes a resource: multiples of 250 change the model identity, other multiples of 170 change the scorer identity, and the remaining resource changes select a task-specific resource uniformly. Every 23rd request changes a guidance string.

Table~\ref{tab:invalidation} compares full flushing, indexed invalidation, versioned keys without pruning, and an intentionally stale key. Each returned record is checked against fresh evaluation of all evidence fields using the same immutable snapshots. Indexed invalidation and versioned keys each require 6937 fresh records, compared with 16\,653 under full flushing. This is a 58.3\% reduction on the constructed schedule. Eager pruning reduces the mean maximum serialized key/value payload from 86.3 to 9.4\,KiB; allocator and reverse-index overhead are excluded. The intentionally stale key returns 9895 wrong hits.

\begin{table}[!htbp]\centering\footnotesize
\caption{Finite resource-change checks: 20 seeds, 1000 logical requests per seed and policy, on a deterministic rendered-record evaluator. No language-model inference is represented. Payload is mean maximum serialised key/value storage per seed, excluding Python/index overhead.}\label{tab:invalidation}
\begin{adjustbox}{max width=\linewidth}
\begin{tabular}{lrrrrr}\toprule
Policy & Hits & Fresh records & Wrong hits & Pruned entries & Payload KiB\\\midrule
flush & 3,347 & 16,653 & 0 & 16,486 & 2.5\\
indexed & 13,063 & 6,937 & 0 & 6,226 & 9.4\\
versioned & 13,063 & 6,937 & 0 & 0 & 86.3\\
stale & 16,477 & 3,523 & 9,895 & 0 & 43.8\\
\bottomrule\end{tabular}
\end{adjustbox}\end{table}

\begin{figure}[!htbp]
\centering
\includegraphics[width=.94\linewidth]{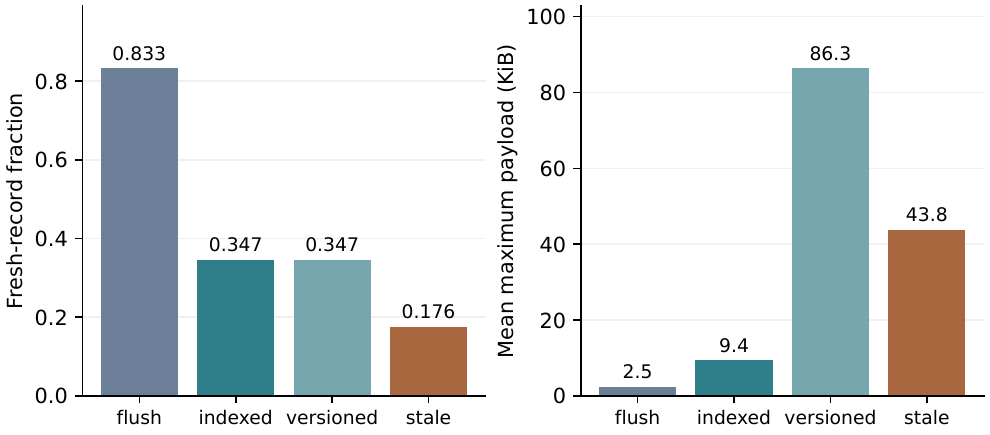}
\caption{Resource-change regression workload. Indexed invalidation and versioned keys have the same miss count. Pruning reduces retained serialized payload. The stale policy's apparent savings include wrong hits; allocator and reverse-index memory are excluded.}
\label{fig:invalidation}
\end{figure}

The two panels of Fig.~\ref{fig:invalidation} show why retention matters even when miss counts agree. The indexed policy prunes 6226 obsolete entries while versioned keys retain them.

The 80\,000 policy requests are correlated checks on a fixed workload family, not independent deployment trials. The resource manifest remains a trust boundary, and the sequential implementation assumes external synchronization for concurrent resource changes. The larger saving in this experiment than in the main workflow comparison reflects the different resource-change distribution and should not be interpreted as a directly comparable application-level saving.

\subsubsection{Cache Service Overhead}
\label{sec:overhead}

The CPU microbenchmark reconstructs six complete records from actual pilot outputs, one for each model/domain combination. Each record receives 10\,000 repeated two-stage key constructions, dictionary lookups, and deep copies. Forty batches of 250 operations are timed using the process CPU clock. Certificates are compiled before timing. Model inference, miss rendering, scoring, invalidation, persistence, and optimizer work are excluded. Serialized record sizes also exclude Python allocation and index overhead.

\begin{table}[!htbp]\centering\footnotesize
\caption{Hit-service microbenchmark on six actual pilot records. Each row uses 10,000 repeated key construction, lookup, and deep-copy operations. CPU microseconds are the mean over 40 batches; range is across batch means. Serialized bytes exclude Python allocation and index overhead. This is not measured application acceleration.}\label{tab:overhead}
\begin{adjustbox}{max width=\linewidth}
\begin{tabular}{llrrr}\toprule
Model & Domain & CPU $\mu$s/hit & Batch range & Record bytes\\\midrule
qwen3\_4b & sentiment & 56.3 & 16.9--277.9 & 314\\
qwen3\_4b & topic & 20.7 & 18.2--30.8 & 478\\
qwen3\_4b & arithmetic & 19.4 & 17.6--22.0 & 656\\
phi3\_mini & sentiment & 18.9 & 17.1--22.9 & 315\\
phi3\_mini & topic & 20.1 & 18.3--23.4 & 492\\
phi3\_mini & arithmetic & 20.1 & 17.4--29.5 & 626\\
\bottomrule\end{tabular}
\end{adjustbox}\end{table}

In Table~\ref{tab:overhead}, five mean hit costs fall between 18.9 and 20.7\,$\mu$s. The Qwen3 sentiment record has the highest mean and the widest batch range despite having the smallest serialized payload. They are not measurements of end-to-end speedup or peak memory. The cost inequality in Section~\ref{sec:budget} requires the omitted operations to be included before it can predict application-level latency.

\subsubsection{Diagnostic Repair as a Simpler Control}\label{sec:repair}

The workflow benchmark exposes which categorical adapter failed, making structured repair an important control. RepairFull eliminates a value only when a task explicitly reports that coordinate as failing, then tries the smallest remaining value. Its observations reset at each epoch, and its proposal rule does not read the contract regime. It stops when the current minibatch is solved. RepairTask uses the same rule with exact task reuse. Both methods retain the initialization, recent-candidate validation selection, and execution budget used by the other methods.

The comparison uses 32 separate seeds (8000--8031), all six regimes, and six methods. A dedicated task RNG supplies identical training and validation batches across policies; proposal randomness therefore cannot alter subsequent task batches. The study contains 1152 runs and 6912 epoch records. All charged executions match physical counters, with no budget violation. Section~\ref{sec:repaircomparisons} reports a separate family of 18 comparisons, 20\,000-draw paired bootstrap intervals, and rank-biserial effects.

\begin{table}[!htbp]\centering\footnotesize
\caption{Additional common-task control: final held-out success, 32 independent seeds per regime. The task RNG is independent of proposal randomness, so all six methods receive the same epoch batches. All methods have a 512-fresh-execution search cap per epoch.}\label{tab:repair}
\begin{adjustbox}{max width=\linewidth}
\begin{tabular}{lrrrrrr}\toprule
Regime & FullEA & FullHill & DPFR-EA & DPFR-Hill & RepairFull & RepairTask\\\midrule
local & 0.747 & 0.693 & 0.764 & 0.586 & 0.890 & 0.890\\
distributed & 0.412 & 0.205 & 0.735 & 0.469 & 0.666 & 0.787\\
global & 0.165 & 0.062 & 0.552 & 0.263 & 0.043 & 0.564\\
recurring & 0.991 & 0.820 & 0.991 & 0.649 & 0.955 & 0.955\\
cascading & 0.700 & 0.599 & 0.757 & 0.546 & 0.835 & 0.835\\
sparse & 0.860 & 0.825 & 0.889 & 0.620 & 0.947 & 0.947\\
\bottomrule\end{tabular}
\end{adjustbox}\end{table}

\begin{figure}[!htbp]
\centering
\includegraphics[width=.98\linewidth]{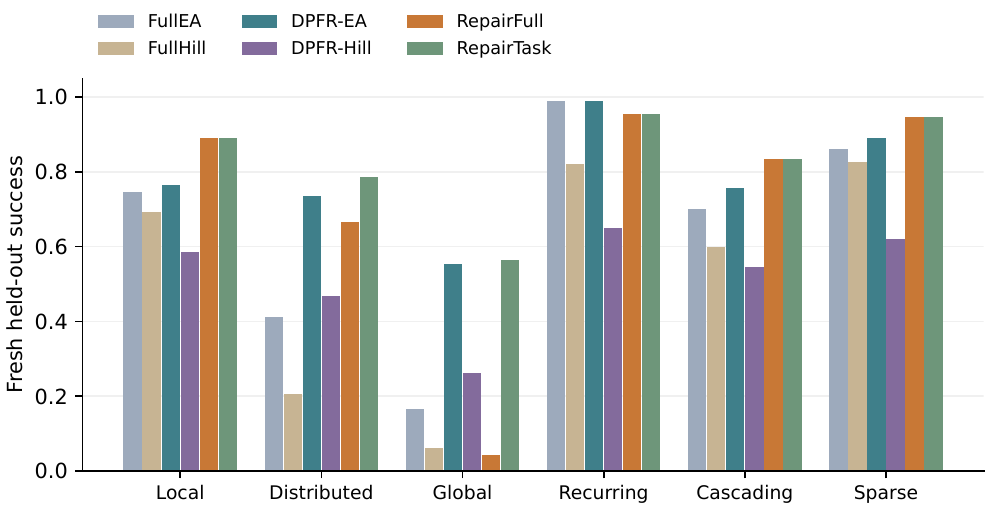}
\caption{Fresh held-out workflow success in the common-task comparison. Every policy receives the same task batches. The repair policy tests whether truthful failure coordinates make a simpler procedure sufficient. Means use 32 seeds per regime; paired uncertainty is reported in Section~\ref{sec:repaircomparisons}.}
\label{fig:repair}
\end{figure}

Table~\ref{tab:repair} and Fig.~\ref{fig:repair} put the largest gain from caching within the repair policy in global drift. The two repair arms have the same reported mean in four regimes.

RepairTask exceeds DPFR-EA by 0.126 in local drift, with a 95\% interval of $[0.067,0.186]$, and by 0.078 in cascading drift, with an interval of $[0.035,0.120]$. The corresponding Holm-adjusted $p$-values are 0.021 and 0.045. The other four comparisons do not survive the family correction. Table~\ref{tab:repaircost} also records an average of 317.4 search executions over six epochs, compared with 1722.4 for DPFR-EA. Full diagnostic repair performs poorly under global drift, with 0.043 success; task reuse raises this to 0.564 by making more enumeration affordable. The benchmark therefore demonstrates an evaluation-budget effect that is also available to a simple repair procedure. It does not establish that evolutionary variation is necessary for recovery.

The CPU account also rules out interpreting fewer executions as evidence of faster search. Table~\ref{tab:repaircost} reports 0.280 seconds for DPFR-EA and 0.014 seconds for FullEA, a roughly twentyfold difference in the opposite direction to the fresh-execution saving. DPFR-EA processes many more logical cases and proposals, so this is not an isolated measurement of cache overhead. It nevertheless shows that fewer evaluator executions do not establish lower elapsed time when the underlying benchmark is cheap. Landscape structure and truthful diagnostic feedback are central to interpreting this result \cite{malanLandscapes}.

\begin{table}[!htbp]\centering\footnotesize
\caption{Mean six-epoch search cost per run in the common-task control. CPU time is descriptive and excludes setup, validation selection, and reporting. The repair policy stops when its minibatch is solved; other searches retain the proposal cap.}\label{tab:repaircost}
\begin{adjustbox}{max width=\linewidth}
\begin{tabular}{lrrrr}\toprule
Method & Executions & Logical cases & Proposals & CPU s\\\midrule
FullEA & 3072.0 & 3072.0 & 321.6 & 0.014\\
FullHill & 3072.0 & 3072.0 & 165.6 & 0.010\\
DPFR-EA & 1722.4 & 48601.9 & 5994.0 & 0.280\\
DPFR-Hill & 2391.7 & 54357.9 & 4255.2 & 0.280\\
RepairFull & 1212.4 & 1212.4 & 38.7 & 0.004\\
RepairTask & 317.4 & 1552.8 & 55.5 & 0.009\\
\bottomrule\end{tabular}
\end{adjustbox}\end{table}

The repair policy resolves the most frequently reported failing coordinate, breaking ties by index, and may retain a tied child to advance enumeration. Its elimination rule is justified by the benchmark's truthful coordinate feedback. Natural-language feedback need not provide the same guarantee.

\paragraph{Complete Paired Repair Comparisons}
\label{sec:repaircomparisons}

The common-task study uses seeds 8000--8031 and a dedicated task RNG independent of proposal draws. All 6912 epoch rows respect the 512-execution search cap and charge every physical execution. Three method comparisons across six regimes form a separate 18-test Holm family. Intervals use 20\,000 paired seed resamples with analysis seed 20261102. Rank-biserial effects omit zero differences. A positive unadjusted interval does not establish significance after correction across the family.

Table~\ref{tab:repairpaired} shows that RepairTask beats RepairFull on all 32 global-drift pairs. The corresponding mean difference of 0.521 has a 95\% interval of $[0.457,0.585]$.

\begin{table}[!htbp]\centering\footnotesize
\caption{Additional repair comparisons. Paired mean differences in success with 95\% percentile intervals (20,000 seed resamples); signed-rank tests use one Holm family of 18 comparisons. W/T/L counts are seed outcomes; the rank-biserial effect is computed after excluding zero differences.}\label{tab:repairpaired}
\begin{adjustbox}{max width=\linewidth}
\begin{tabular}{lllrrrr}\toprule
A versus B & Regime & Difference [95\% CI] & $p_{\rm Holm}$ & $r_{\rm rb}$ & W/T/L & $n$\\\midrule
RepairTask / DPFR-EA & local & +0.126 [+0.067, +0.186] & 0.021 & +0.78 & 18/11/3 & 32\\
RepairTask / DPFR-EA & distributed & +0.052 [+0.002, +0.103] & 0.42 & +0.47 & 14/12/6 & 32\\
RepairTask / DPFR-EA & global & +0.012 [-0.025, +0.049] & 1 & +0.19 & 9/18/5 & 32\\
RepairTask / DPFR-EA & recurring & -0.036 [-0.063, -0.010] & 0.42 & -0.69 & 1/22/9 & 32\\
RepairTask / DPFR-EA & cascading & +0.078 [+0.035, +0.120] & 0.0453 & +0.72 & 18/12/2 & 32\\
RepairTask / DPFR-EA & sparse & +0.057 [+0.022, +0.094] & 0.0989 & +0.77 & 12/18/2 & 32\\
RepairFull / FullEA & local & +0.143 [+0.089, +0.201] & 0.00232 & +0.99 & 18/13/1 & 32\\
RepairFull / FullEA & distributed & +0.254 [+0.167, +0.344] & 0.000434 & +0.88 & 27/2/3 & 32\\
RepairFull / FullEA & global & -0.122 [-0.172, -0.079] & 6.6e-05 & -0.98 & 2/3/27 & 32\\
RepairFull / FullEA & recurring & -0.036 [-0.063, -0.010] & 0.42 & -0.69 & 1/22/9 & 32\\
RepairFull / FullEA & cascading & +0.135 [+0.078, +0.196] & 0.00353 & +0.93 & 18/12/2 & 32\\
RepairFull / FullEA & sparse & +0.087 [+0.048, +0.128] & 0.00747 & +0.92 & 16/14/2 & 32\\
RepairTask / RepairFull & local & +0.000 [+0.000, +0.000] & 1 & +0.00 & 0/32/0 & 32\\
RepairTask / RepairFull & distributed & +0.121 [+0.061, +0.189] & 0.0243 & +1.00 & 12/20/0 & 32\\
RepairTask / RepairFull & global & +0.521 [+0.457, +0.585] & 1.43e-05 & +1.00 & 32/0/0 & 32\\
RepairTask / RepairFull & recurring & +0.000 [+0.000, +0.000] & 1 & +0.00 & 0/32/0 & 32\\
RepairTask / RepairFull & cascading & +0.000 [+0.000, +0.000] & 1 & +0.00 & 0/32/0 & 32\\
RepairTask / RepairFull & sparse & +0.000 [+0.000, +0.000] & 1 & +0.00 & 0/32/0 & 32\\
\bottomrule\end{tabular}
\end{adjustbox}\end{table}

\subsubsection{Stochastic Scores and Confirmation}
\label{sec:stochastic}

A deterministic key does not make the value associated with that key deterministic. Suppose a fresh binary score is flipped independently with probability $q$. A cache entry retains one realized draw. Repeatedly returning that draw correlates subsequent observations and can preserve an initially optimistic error. Before adaptive selection, the expected error of a fresh draw is $q$. After selection, however, hit-weighted error can exceed $q$ because promising but erroneous records may be visited more often. Independent validator and proposal RNG streams prevent validation from accidentally consuming proposal randomness, but changes in observed scores can still alter the adaptive search trajectory.

For a fixed true binary score $y^\star$, write $Y_i=y^\star\oplus\eta_i$, where the flips $\eta_i$ are independent Bernoulli variables with probability $q$. Then $p=\mathbb E[Y_i]=q+(1-2q)y^\star$. For a fixed, non-adaptive number $m\geq1$ of observations,
\begin{equation}
 \begin{aligned}
 \mathbb E[\overline Y_{\rm fresh}]&=\mathbb E[\overline Y_{\rm reuse}]=p,\\
 \operatorname{Var}(\overline Y_{\rm fresh})&=\frac{p(1-p)}{m},
 \qquad
 \operatorname{Var}(\overline Y_{\rm reuse})=p(1-p),
 \end{aligned}
 \label{eq:reusevariance}
\end{equation}
where $\overline Y_{\rm fresh}=m^{-1}\sum_{i=1}^mY_i$ and $\overline Y_{\rm reuse}=Y_0$. Independence gives the first variance; repeated use of the same draw gives the second. Reused observations therefore do not provide $m$ independent samples, even though the two estimators have the same marginal expectation. These expressions apply before adaptive selection and are not confidence intervals for the hit-weighted empirical errors reported below.

The recorded 64-seed workflow comparison is repeated at $q=0.05$ and $q=0.10$, including budget-limited and unbounded full evaluation. True-score audits of noisy records are charged to a separate diagnostic account and excluded from the search budget. They are analysis overhead, not free production checks. Final held-out testing always uses fresh true scoring.

\begin{table}[!htbp]\centering\footnotesize\setlength{\tabcolsep}{4pt}
\caption{Stochastic validator (deterministic-scoring condition violated). Flip rate $q$ is the probability that each fresh validator outcome is wrong. Error columns are measured against the true outcome during search. Success is final held-out success with true scoring (64 seeds, six regimes).}\label{tab:stochastic}
\begin{adjustbox}{max width=\linewidth}
\begin{tabular}{lrrrrr}\toprule
$q$ & Fresh error & Hit error & DPFR-EA & Full EA (512) & Full EA (unb.)\\\midrule
0.0 & -- & -- & 0.768 & 0.674 & 0.770\\
0.05 & 0.050 & 0.100 & 0.621 & 0.551 & 0.692\\
0.1 & 0.101 & 0.202 & 0.519 & 0.483 & 0.621\\
\bottomrule\end{tabular}
\end{adjustbox}\end{table}

\begin{figure}[!htbp]
\centering
\includegraphics[width=.95\linewidth]{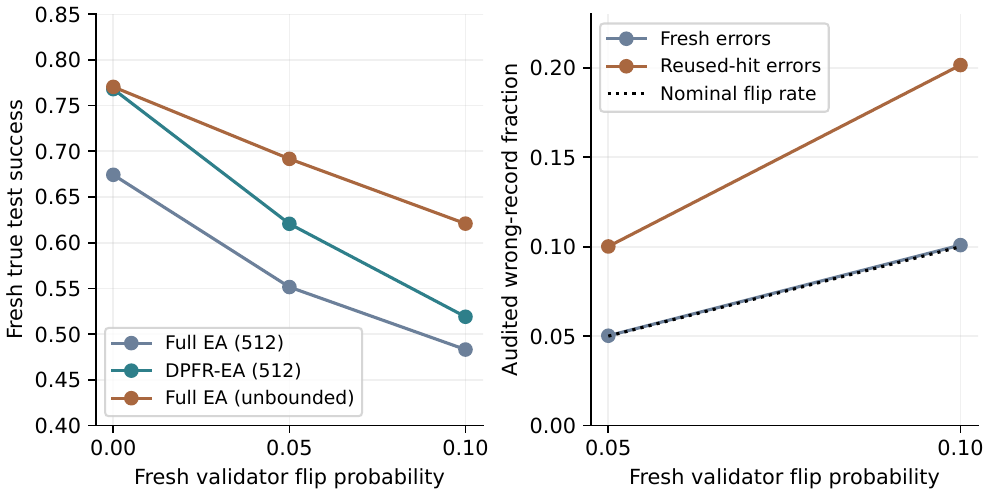}
\caption{Corrected noisy-validator study. Left: final fresh true success, averaged across 64 seeds and six regimes. Right: observed fresh and reused-hit error fractions for DPFR-EA. Lines connect observed summaries; repeated hits are dependent. Diagnostic truth executions are accounted for separately.}
\label{fig:noise}
\end{figure}

Table~\ref{tab:stochastic} and the right panel of Fig.~\ref{fig:noise} show that cached hits are more often wrong than fresh draws. The observed fresh-error and hit-error rates are approximately 0.050 and 0.100 at $q=0.05$, and 0.101 and 0.202 at $q=0.10$, respectively. The left panel shows DPFR-EA between budget-limited and unbounded FullEA at both positive flip rates. A fixed-budget advantage in this setting therefore does not establish evidence exactness. Table~\ref{tab:stochastic_paired} shows that, after Holm correction, DPFR-EA trails unbounded FullEA in two regimes at $q=0.05$ and four at $q=0.10$.

The confirmation study varies the number of additional draws per cache hit, $k\in\{0,1,2,4\}$, at $q=0.10$ over 16 seeds. Every confirmation draw executes the workflow and is charged to the search budget. Admission reserves $k+1$ executions per prospective hit, covering the confirmation draws and a possible rejection followed by a fresh evaluation. This conservative reservation can leave unused budget. Increasing $k$ changes both the sampling procedure and the amount of search affordable under the same cap; it does not restore the deterministic trajectory-preservation result.

An independent evidence audit identifies a different failure mode. An alternative diagnostic mask hashed the full genome even though the cache key used only its visible projection. Scalar scores remained correct, but 636\,942 of 6\,742\,450 hits (9.45\%) returned the wrong failure locus. Restricting the diagnostic mask to depend on the visible projection produced no score or locus mismatches across 6\,689\,261 audited hits. This result illustrates why scalar-score agreement alone cannot establish preservation of the evidence used by reflection.

\begin{table}[!htbp]\centering\footnotesize
\caption{Paired difference in final held-out success, DPFR-EA minus unbounded full evaluation, by regime and flip rate ($64$ seeds). $\dagger$: Holm-significant within the comparison ($p<0.05$).}\label{tab:stochastic_paired}
\begin{adjustbox}{max width=\linewidth}
\begin{tabular}{lcccccc}\toprule
Flip rate $q$ & Local & Distributed & Global & Recurring & Cascading & Sparse\\\midrule
0.05 & -0.050 & -0.154$\dagger$ & -0.123$\dagger$ & +0.016 & -0.085 & -0.032\\
0.1 & -0.126$\dagger$ & -0.158$\dagger$ & -0.102$\dagger$ & -0.039 & -0.125$\dagger$ & -0.061\\
\bottomrule\end{tabular}
\end{adjustbox}\end{table}

For the confirmation gate, let $s_0$ be the stored binary observation and let $s_1,\ldots,s_k$ be new independent noisy observations obtained through charged executions. The gate reuses $s_0$ only when more than half of the $k+1$ observations agree with it; a tie rejects. Rejection triggers another charged fresh execution and replaces the record. Hit-error fractions refer only to accepted reused records. The gate checks scalar-score agreement, not complete text or diagnostic equivalence.

An exact single-hit calculation clarifies the trade-off. Let $\rho$ be the probability that the stored score is wrong at a prospective hit, and assume that the new validator flips are independent with $0<q<1/2$. The stored observation itself contributes one agreeing vote. The gate therefore requires at least $\ell_k=\lfloor(k+1)/2\rfloor$ agreements among the $k$ new draws. Define
\begin{equation}
 A_k(t)=\sum_{j=\ell_k}^{k}\binom{k}{j}t^j(1-t)^{k-j},
 \qquad A_0(t)=1.
 \label{eq:gateaccept}
\end{equation}
When the stored score is wrong, each new draw agrees with it with probability $q$; when it is correct, that probability is $1-q$. The acceptance probability and the error probability conditional on accepting the stored score are
\begin{equation}
 \begin{aligned}
 \pi_k(\rho,q)&=\rho A_k(q)+(1-\rho)A_k(1-q),\\
 e_k(\rho,q)&=\frac{\rho A_k(q)}{\pi_k(\rho,q)}.
 \end{aligned}
 \label{eq:gateerror}
\end{equation}
If rejection triggers one additional independent fresh score, the expected number of charged fresh executions and the error probability of the final returned score are
\begin{equation}
 \begin{aligned}
 \mathbb E[N_{\rm fresh}]&=k+1-\pi_k(\rho,q),\\
 e_k^{\rm return}(\rho,q)&=\rho A_k(q)+[1-\pi_k(\rho,q)]q.
 \end{aligned}
 \label{eq:gatecost}
\end{equation}
The first term in the returned-score error is the probability of accepting a wrong stored score. The second is the probability of rejecting and then obtaining a wrong replacement. This returned-score error is defined over all prospective hits, whereas the wrong-hit rate in Table~\ref{tab:confirmation} is conditional on acceptance.

The non-monotonicity follows from $A_1(t)=t$ and $A_2(t)=2t-t^2$. For $0<\rho<1$ and $0<q<1/2$,
\begin{equation}
 \frac{e_2/(1-e_2)}{e_1/(1-e_1)}
 =\frac{2-q}{1+q}>1,
 \label{eq:gateodds}
\end{equation}
so $e_2>e_1$ throughout this parameter range, not only for one numerical example. For the analytical illustration $\rho=q=0.10$, the accepted-hit errors are approximately 1.22\% and 2.09\%, respectively. Both settings have returned-score error 2.8\%, while their expected fresh charges are 1.18 and 2.09. The additional draw changes the voting threshold and need not reduce the conditional error among accepted records. Moreover, when confirmations execute the full workflow, every $k\geq1$ incurs at least one fresh execution per prospective hit. The gate therefore trades additional work for scalar-score reliability; it does not save fresh executions on that lookup. The study's $k+1$ reservation is a valid upper bound, although it is loose at $k=0$, where the stored score is accepted without a fresh confirmation draw.

Adaptive visitation and replacement can change $\rho$, so these illustrative values are not predictions of the hit-weighted errors in the adaptive experiment. Correlated validator errors also invalidate the binomial calculation. A production system cannot infer $\rho$ from hit counts alone, and the gate supplies no equality guarantee for generated text, diagnostics, or state transitions. The package verifies the stated formulas by exact enumeration separately from the performance experiments.

\begin{table}[!htbp]\centering\footnotesize
\caption{Confirmation at validator flip probability 0.10. Six-epoch totals averaged over 96 runs (16 seeds by six regimes). Executions include all confirmation draws; audits are separate. Wrong hit is the audited error fraction among records actually reused after the confirmation gate. Success is the mean final fresh true score. The maximum per-epoch search execution count is at most 512 for every row.}\label{tab:confirmation}
\begin{adjustbox}{max width=\linewidth}
\begin{tabular}{rrrrrr}\toprule
Extra draws $k$ & Search executions & Confirm draws & Proposals & Wrong hit & Success\\\midrule
0 & 1598.5 & 0.0 & 6095.1 & 0.200 & 0.482\\
1 & 3009.9 & 2309.2 & 279.4 & 0.003 & 0.568\\
2 & 2986.9 & 2665.0 & 145.5 & 0.004 & 0.476\\
4 & 2952.6 & 2741.3 & 60.5 & 0.001 & 0.423\\
\bottomrule\end{tabular}
\end{adjustbox}\end{table}

\begin{table}[!htbp]\centering\footnotesize
\caption{Final success with confirmation, by regime (16 seeds; descriptive means). Confirmation changes the sampling policy and the affordable number of proposals.}\label{tab:confirmregimes}
\begin{adjustbox}{max width=\linewidth}
\begin{tabular}{rrrrrrr}\toprule
$k$ & Local & Distributed & Global & Recurring & Cascading & Sparse\\\midrule
0 & 0.496 & 0.317 & 0.141 & 0.818 & 0.505 & 0.614\\
1 & 0.657 & 0.356 & 0.092 & 0.941 & 0.543 & 0.819\\
2 & 0.558 & 0.191 & 0.037 & 0.949 & 0.384 & 0.738\\
4 & 0.404 & 0.151 & 0.039 & 1.000 & 0.259 & 0.683\\
\bottomrule\end{tabular}
\end{adjustbox}\end{table}

Table~\ref{tab:confirmation} shows the highest pooled success at $k=1$ and the lowest accepted-hit error at $k=4$. Increasing $k$ from one to four also reduces the average number of proposals from 279.4 to 60.5. Table~\ref{tab:confirmregimes} shows that the best observed setting varies by regime. One draw leads in four regimes, while global drift favors zero and recurring drift favors four. Repeated observations of a cached score are dependent and should not be treated as independent statistical trials. Seed-paired true held-out results provide the uncertainty basis for the noisy comparisons. The noisy Holm families contain the six regimes of each named comparison and are separate from the deterministic 66-test family. A production system without a truth oracle cannot assume that the diagnostic audit account is freely available.

\subsubsection{Historical Replay and Evidence Boundaries}
\label{sec:historical}

\begin{figure}[!htbp]
\centering
\includegraphics[width=.95\linewidth]{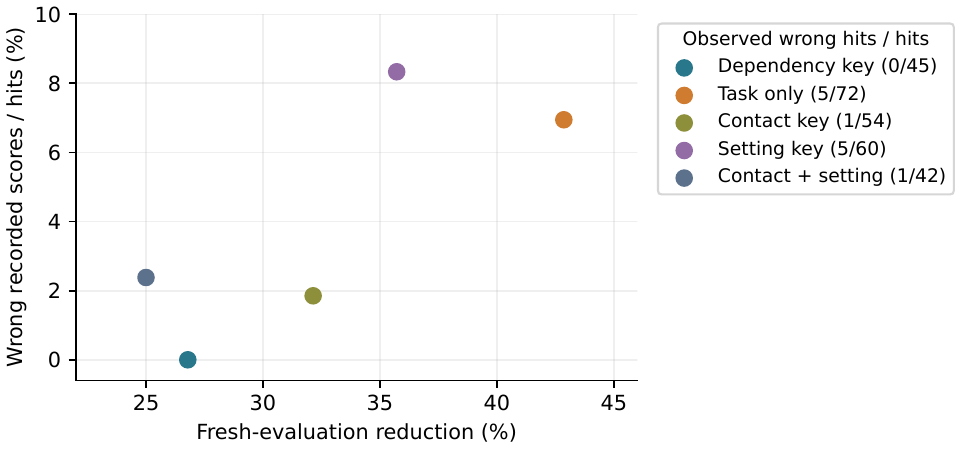}
\caption{Historical replay trade-off between reuse and wrong recorded scores. Points are observed proportions on a fixed lookup stream. Repeated hits are dependent, so no binomial confidence interval is attached. A score match does not prove complete reflection-evidence preservation.}
\label{fig:trace}
\end{figure}

\begin{revision}
The historical Qwen3-0.6B/GEPA ToolSandbox archive provides a separate tool-use workload. Table~\ref{tab:trace} covers six unique streams and 168 lookups. The dependency key gives 45 hits with matching recorded scores. The task-only key gives 72 hits, five with wrong scores. Figure~\ref{fig:trace} shows the corresponding change in observed fresh-work reduction from 26.8\% to 42.9\%, with wrong scores increasing from zero to 6.9\% of hits.

We also replayed the six native streams against the archived rollout evidence. We joined each lookup to its recorded fresh rollout by order, task, condition, candidate, and score. The full-candidate cache produced zero hits. The key built from the archived task footprints produced 45 hits. Each matched the recorded score, diagnostic payload, and ordered conversation, including tool observations. The check covers these archived fields. The task footprints are specific to the archive, and the comparison leaves live state-transition replay open.
\end{revision}

\begin{table}[!htbp]\centering\footnotesize
\caption{Replay on the archived Qwen3/GEPA streams: six unique streams, 168 case lookups. Reduction equals hits divided by lookups. Wrong hits have a stored score different from the recorded score. Hit rates describe this fixed replay; repeated hits can be dependent.}\label{tab:trace}
\begin{adjustbox}{max width=\linewidth}
\begin{tabular}{lrrrrr}\toprule
Policy & Fresh & Hits & Red. (\%) & Wrong & Wrong (\%)\\\midrule
Dependency key & 123 & 45 & 26.8 & 0 & 0.0\\
Task only & 96 & 72 & 42.9 & 5 & 6.9\\
Contact key & 114 & 54 & 32.1 & 1 & 1.9\\
Setting key & 108 & 60 & 35.7 & 5 & 8.3\\
Contact+setting & 126 & 42 & 25.0 & 1 & 2.4\\
Candidate only & 168 & 0 & 0.0 & 0 & --\\
\bottomrule\end{tabular}
\end{adjustbox}\end{table}

\begin{table}[!htbp]\centering\footnotesize
\caption{Historical model ledger by run and phase. Primary totals 762; separate controls total 224. Frozen rows have no optimisation. Seven interrupted generation records and 36 request-cache-hit records are excluded as stated in the aggregate ledger. Later local-model and follow-up generations are separate datasets.}\label{tab:runledger}
\begin{adjustbox}{max width=\linewidth}
\begin{tabular}{llrlrrrr}\toprule
Archive & Arm & Seed & Names & Actor & Reflector & Fresh test & Total\\\midrule
primary & GEPA & 0 & original & 40 & 5 & 18 & 63\\
primary & GEPA & 0 & renamed & 51 & 5 & 19 & 75\\
primary & Task & 0 & original & 32 & 5 & 18 & 55\\
primary & Task & 0 & renamed & 33 & 5 & 19 & 57\\
primary & GEPA & 1 & original & 37 & 5 & 18 & 60\\
primary & GEPA & 1 & renamed & 38 & 5 & 19 & 62\\
primary & Task & 1 & original & 28 & 5 & 18 & 51\\
primary & Task & 1 & renamed & 29 & 5 & 19 & 53\\
primary & GEPA & 2 & original & 49 & 5 & 18 & 72\\
primary & GEPA & 2 & renamed & 40 & 5 & 19 & 64\\
primary & Task & 2 & original & 35 & 5 & 18 & 58\\
primary & Task & 2 & renamed & 31 & 5 & 19 & 55\\
primary & Frozen & - & original & 0 & 0 & 18 & 18\\
primary & Frozen & - & renamed & 0 & 0 & 19 & 19\\
control & Request & 0 & original & 32 & 5 & 18 & 55\\
control & Request & 0 & renamed & 33 & 5 & 19 & 57\\
control & Both & 0 & original & 32 & 5 & 18 & 55\\
control & Both & 0 & renamed & 33 & 5 & 19 & 57\\
\bottomrule\end{tabular}
\end{adjustbox}\end{table}

Table~\ref{tab:runledger} reconciles 762 primary generations and 224 separate-control generations, for a total of 986. Seven interrupted raw lines are excluded from completed primary generations. Thirty-six request-cache hits are requests rather than fresh generations. The later initial pilot contains 850 generations, and the Qwen3 follow-up contains 480; these are separate datasets. The extension ledger in Section~\ref{sec:modelcosts} counts only its own physical generations.

\begin{revision}
The historical and local-model replays use separate workloads and denominators. The supplied trace extracts and replay code reproduce the hit and work counts from the recorded identities and digests. The historical audit covers the archived evidence fields, while the local-model audit checks the logged optimizer-visible record.
\end{revision}

\subsection{Discussion}\label{sec:discussion}

\begin{revision}
A sound key preserves every field the policy can read (RQ1). The controlled workflow checks agree at 1,152 epoch checkpoints under equal logical budgets, and the physical-model audit agrees on the ordered records and reflection streams in all 19 comparisons. In the historical tool-use replay, the 45 footprint-based hits also match the archived diagnostics and conversation. An agent that writes to persistent memory or changes an external resource still requires a verified reset or reproduction of the relevant transition.

\begin{latestrevision}
Under a fixed logical budget, the model comparisons isolate avoided work (RQ2). Projected keys reuse records across candidate changes, and exact-request caching captures the same inference reuse on the tested single-request tasks. The post-render record control captures the same whole-record hits after rendering. Caching the scorer independently avoids additional scoring and still reconstructs the current reflection inputs. An early whole-record hit can avoid more of the evaluation pipeline. Its practical advantage depends on the cost of the stages it bypasses. Under a fixed fresh-execution cap, reuse funds extra proposals. The gains in distributed and global workflow drift illustrate this effect. In local and cascading drift, the shared-task study instead favours direct diagnostic repair, which can exploit the failure locations supplied by the benchmark.
\end{latestrevision}

Fresh held-out tests assess the selected instructions (RQ3). The physical runs keep the logical search policy fixed and leave saved calls unspent. Among the two Qwen2.5-1.5B seeds, one selected instruction corrects two answers and introduces one regression, a net gain of $1/48$. The other matches the frozen instruction's score. The improved instruction retains a labelled training example, which leaves the source of its gain unresolved. The 28 physical cells include cache arms coupled within seeds. Independent search seeds are the unit of replication for quality.

\begin{latestrevision}
The failure controls show why reuse must account for the evidence consumed by reflection (RQ4). A resource change can invalidate a record even when the rendered request is unchanged. Equal scores and outputs can accompany different candidate guidance, and a noisy validator can replay one erroneous draw on every hit. The experiments establish a domain-specific contribution: they connect complete-record validity to the search trajectory and the work charged at admission, and identify where narrower cache keys lose evidence. The underlying projection and invalidation mechanisms belong to established dependency memoization. A more general algorithmic novelty claim remains unproven.
\end{latestrevision}
\end{revision}

\subsection{Limitations}\label{sec:limitations}

\begin{revision}
The workflow benchmark exposes reliable failure coordinates in a small categorical repair space. This makes dependencies inspectable and helps explain the strength of diagnostic repair. The original workflow grid shares randomness between task and proposal generation, while the common-task repair study separates those streams. Their results describe distinct experimental designs.

The physical runs use quantized models, short self-reflective searches, and small public-data subsets. Model, template, token allowance, and protocol effects are confounded. The Qwen3 follow-up and two added models share the 48-case split, and Phi-3-mini belongs to the earlier pilot. Pretraining exposure to the test examples remains unknown. A repeatable quality claim requires independent searches under a common total-resource budget, with fixed splits and sample sizes planned for a stated minimum useful gain.

\begin{latestrevision}
The replay comparisons measure operations on fixed, archived traces. The per-cache entry limits do not control total bytes, and the tested scorers perform inexpensive label or numeric matching. The timing and memory trade-offs require a matched-hardware study of a live, multistage workload with substantial feedback or evaluation costs. Such a study would hold the policy and memory budget fixed across native GEPA and the added cache arms, measure complete search cost, and verify the required state transitions. The present evidence supports record agreement and work accounting within the declared execution boundary.
\end{latestrevision}
\end{revision}

\section{Conclusion}\label{sec:conclusion}

\begin{latestrevision}
DPFR makes the complete evaluation record the unit of reuse in reflective prompt search. A sound dependency key and deterministic execution allow a valid hit to preserve the score, output and diagnostics used by the policy. Coupled runs then follow the same served trajectory when relevant state is reset or reproduced. Batch reservations keep fresh evaluations within the remaining budget. These results specify how established dependency memoization applies when evaluation feeds both selection and reflection. At equal logical budgets, DPFR-EA and full evaluation agreed on selected genomes and held-out scores at all 1,152 workflow checkpoints. Under a cap of 512 fresh executions per epoch, reuse allowed more proposals and raised mean final held-out success from 67.4\% to 76.8\%. Gains in distributed and global drift survived Holm correction across 66 comparisons. On shared tasks, diagnostic repair with reuse performed better in local and cascading drift and averaged 317.4 fresh executions per run against 1,722.4 for DPFR-EA. The workflow results therefore support a budget effect that depends on the structure of the search problem. Across four language models, all 19 coupled comparisons agreed on records and reflection streams. Task reuse reduced optimization generations by 32--48\% relative to native GEPA when seeds were pooled within each model and protocol. In replay, projected keys added 196 whole-record hits over full-candidate keys, and exact-request caching matched the actor savings. Post-render caching matched the projected hit positions, and a separate scorer cache cut scorer calls from 361 to 243. An early whole-record hit can avoid rendering, record assembly and any other work that a narrower cache leaves to run. The stale-guidance control shows why a scorer result and the entire record require different keys. Repeatable improvements in LLM task quality and end-to-end speed remain open. A live workflow with substantial tool or evidence costs would test whether early whole-record hits repay their overhead under a common resource budget. Independent search replications would then show whether the resulting savings can improve held-out outcomes.
\end{latestrevision}

\setlength{\bibsep}{0pt}
\renewcommand{\bibfont}{\footnotesize\setlength{\baselineskip}{11.5pt}}
\bibliographystyle{elsarticle-num}
\bibliography{references}
\end{document}